%% file: iclr2026_conference.tex
\PassOptionsToPackage{x11names,dvipsnames,table}{xcolor}

\documentclass{MITcsail}
\renewcommand{\runningtitle}{Measuring Generalization Surprise in AI} %
\renewcommand{\paperdate}{2026-12-31} %
\input{math_commands.tex}

\usepackage{xcolor} %

\usepackage{float}
\usepackage{microtype}
\usepackage{graphicx}
\usepackage{subfigure}   %
\usepackage{booktabs}    %
\usepackage{tabularx}    %
\usepackage{array}       %
\usepackage{multirow}
\usepackage{xspace}
\usepackage{relsize}
\usepackage{epigraph}
\usepackage{pifont}      %

\usepackage{amsmath}
\usepackage{amssymb}
\usepackage{mathtools}
\usepackage{amsthm}

\newcolumntype{C}[1]{>{\centering\arraybackslash}p{#1}}
\definecolor{primordial}{HTML}{d1495b}
\definecolor{knowledge}{HTML}{00798c}
\definecolor{others}{HTML}{30638e}
\definecolor{nd}{HTML}{edae49}

\usepackage[numbers,sort&compress]{natbib}
\usepackage{hyperref}
\usepackage{url}
\definecolor{citegray}{gray}{0.55}
\hypersetup{colorlinks=true,linkcolor=orange,citecolor=citegray,urlcolor=orange}

\makeatletter
\newif\ifbib@appendix
\AddToHook{cmd/appendix/before}{\global\bib@appendixtrue}
\let\bib@citex\NAT@citexnum
\def\NAT@citexnum[#1][#2]#3{%
  \ifbib@appendix\else
    \@for\bib@key:=#3\do{%
      \edef\bib@key{\expandafter\@firstofone\bib@key\@empty}%
      \global\@namedef{bib@main@\bib@key}{}}%
  \fi
  \bib@citex[#1][#2]{#3}}
\newif\ifbib@skipping
\newsavebox\bib@discard
\newcommand\bib@endskip{\ifbib@skipping\egroup\global\bib@skippingfalse\fi}
\let\bib@item\@lbibitem
\def\@lbibitem[#1]#2{%
  \bib@endskip
  \@tempswafalse
  \@ifundefined{bib@main@#2}%
    {\ifbib@appendix\@tempswatrue\fi}%
    {\ifbib@appendix\else\@tempswatrue\fi}%
  \if@tempswa\expandafter\@firstoftwo\else\expandafter\@secondoftwo\fi
    {\bib@item[#1]{#2}}%
    {\global\advance\c@NAT@ctr\@ne
     \global\bib@skippingtrue
     \setbox\bib@discard\vbox\bgroup
       \let\par\@@par\everypar{}\hbadness\@M\vbadness\@M\hfuzz\maxdimen\vfuzz\maxdimen}}
\let\bib@endlist\endthebibliography
\def\endthebibliography{\bib@endskip\bib@endlist}
\newcommand\appendixbibliography{%
  \begingroup
    \renewcommand\refname{Appendix References}%
    \@input@{\jobname.bbl}%
  \endgroup}
\makeatother

\usepackage{placeins} %

\newcommand{\bmhead}[1]{\paragraph*{#1.}}

\usepackage[textsize=tiny]{todonotes}
\usepackage[capitalize,noabbrev]{cleveref}
\makeatletter
\AddToHook{cmd/appendix/before}{%
    \def\cref@section@alias{appendix}%
    \def\cref@subsection@alias{appendix}%
    \def\cref@subsubsection@alias{appendix}%
}
\makeatother

\theoremstyle{plain}

\theoremstyle{definition}
\newtheorem{definition}{Definition} %

\theoremstyle{remark}

\newcommand{\school}[3]{\mbox{\raisebox{-0.5\height+0.5ex}{\includegraphics[height=1.2em]{figures/logos/#1.png}}\hspace{0.35em}$^{#2}$#3}}

\begin{document}

\title{{Fighting Goodhart’s Law: \\[2pt] Measuring Generalization Surprise in AI}}

\author{%
Lexin Zhou$^{1,*,\dagger}$,
Michel Liao$^{1,*,\dagger}$,
Ruiyu Wang$^{2}$,
Kaiqu Liang$^{1}$,
Boyi Wei$^{1}$,
Zeyu Shen$^{1}$,
Wenhao Chai$^{1}$,
James Zhang$^{1}$,
Luxi He$^{1}$,
Hayoung Jung$^{1}$,
Siji Chen$^{1}$,
Bo Peng$^{1}$,
Narutatsu Ri$^{1}$,
Chenyue Li$^{3}$,
Kylie Zhang$^{1}$,
Zirui Cheng$^{1}$,
Joie Zhang$^{1}$,
Zhuofu Chen$^{1}$,
Zhifei Li$^{1}$,
Jiashi Yin$^{1}$,
Ethan Kim$^{1}$,
Chengyue Zhang$^{4}$,
Kincaid MacDonald$^{1}$,
Nimra Nadeem$^{1}$,
Patty Liu$^{1}$,
Naicheng He$^{1}$,
Sunny Yu$^{1}$,
Kei Yasoda$^{1}$,
Kai Yamagami$^{1}$,
Blossom Metevier$^{1}$,
Chung Peng Lee$^{1}$,
Dominik Stammbach$^{1}$,
Thomas L. Griffiths$^{1}$,
Peter Henderson$^{1}$\\[0.7em]
\normalfont{\small \school{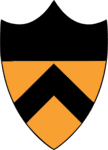}{1}{Princeton University}\hspace{1.5em}\school{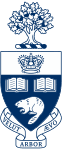}{2}{University of Toronto}\hspace{1.5em}\school{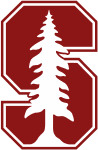}{3}{Stanford University}\hspace{1.5em}\school{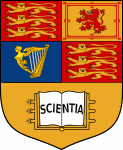}{4}{Imperial College}}
}

\maketitle
\thispagestyle{firstpagestyle}
\begingroup
\renewcommand{\thefootnote}{}%
\footnotetext{$^{*}$Equal contribution. $^{\dagger}$Corresponding authors: \texttt{\{lz5066, michel.liao\}@princeton.edu}. We open-source our data, code, results, and an interactive experiment viewer: \url{https://generalizationsurprise.ai/}.}
\endgroup

\begin{abstract}
AI evaluation shapes users', researchers', and policymakers' expectations of AI systems, yet the evaluation literature often overlooks evaluating AI systems' difficult-to-predict generalization.
To address this, we introduce \textit{generalization surprise}, a metric approximating how surprised people would be by an AI system's performance on a new problem, given reported evaluation results. 
Using a
model
of human expectations, we evaluate five families of AI systems on a new suite of 81 diverse benchmarks,  \textit{GeneralBench}, and demonstrate our metric's useful properties.
First, generalization surprise can identify AI systems that generalize better than others, even if they appear indistinguishable based on standard benchmark scores.
Second, our metric can penalize inflated performance that cannot generalize (e.g., reward hacking, overfitting to the test set).
Third, generalization surprise provides a scalable approach to identifying surprising failure patterns.
We create \textit{SurpriseBench}, a collection of problems on which frontier AI systems score at most 21\% and fail in ways not apparent from frontier evaluations.
Fourth, our metric exposes gaps in frontier model cards and identifies %
improvements to reduce surprise.
We hope these contributions advance the frontier of AI evaluation toward generalized AI systems that match human expectations.
\end{abstract}

\section{Introduction}
\label{submission}

Proper evaluations have the potential to empower people to better understand AI systems, allowing stakeholders (e.g., users, researchers, policymakers) to better steer the trajectory of future AI systems \citep{ethayarajh2020utility, birhane2022values, liang2022holistic,zhou2026general}. Since frontier AI systems are involved in increasingly high-stakes decision-making, the industry standard has shifted to accompanying the releases of AI systems with model cards containing suites of benchmarks that aggregate a range of challenging tasks
\citep{modelcards, openai, anthropic2026fable, deepmind2026gemini31pro}%
. 
Paradoxically, despite their intended role in informing stakeholders, current evaluations often fail to characterize myriad unexpected behaviors and failure modes \citep{zhou2024larger, qi2024visual, qi2024fine, betley2026training, murray2026chunky, gu2026evaluating, rabanser2026towards, clusmann2026safety, oai_huggingface_incident}, forcing many to rely on ad-hoc out-of-distribution ``vibe checks'' to superficially intuit the capabilities of AI systems \citep{vibetesting}.

We attribute this disconnect to 
two unsolved, intertwined %
challenges. The first challenge is the \textit{opaqueness of generalizability} of AI systems, where they can fail to maintain the reported performance on benchmark suites when used on untested tasks that are perceived as similar by humans.
Achieving this human-centric notion of generalization is vital to reduce undesirable surprises since AI usage during deployments is highly dynamic and diverse, unlike existing evaluations that tend to prioritize subtasks that are most convenient to evaluate and hill-climb within given domains \citep{raji2021everything, kapoor2025agents, kapoor2026openworld}. The second challenge is that existing \textit{evaluation suites overlook the importance of reducing surprises} when releasing new frontier AI systems. For example, when an evaluation is gamed or biased toward certain domains, it provides misleading or limited information about how the system will behave %
during deployment%
.

Addressing these two challenges is critical for \textit{patching surprising generalization failures} and ensuring that humans can \textit{reliably form expectations about AI behavior}, fostering a broader positive real-world impact of AI. Yet doing so has been difficult. The field still lacks theories and scalable measurement frameworks for evaluating AI's generalization and using such measurements to systematically guide AI training. The current practice for measuring generalization is to rely on a set of privately held-out internal benchmarks, containing test data that are explicitly excluded from the training corpus \citep{geminiteam2025gemini25, openai2026swebench, anthropic2026fable5mythos5}. However, as frontier AI systems are trained on increasingly diverse training corpora and environments, it has become much harder to define the boundaries between in-distribution and out-of-distribution since training data may contain highly similar or semantically equivalent instances of held-out evaluation tasks \citep{spiesberger2026soft}; this limits the scalability of these internal evaluations. %
Moreover, to the best of our knowledge, no established measurement tool exists for characterizing how an evaluation suite shapes human expectations about AI behavior, or the extent to which these expectations are broken or fulfilled in novel situations.
 
To address these issues, we introduce a formal framework for measuring \textit{generalization surprise} %
that utilizes a \textit{generalization model} trained with psychometric features encoding human expectations of an AI system's performance, given knowledge of that system's performance on a previous evaluation suite%
.
This allows us to define (i) robust metrics for characterizing the generalization of AI systems across a wide range of domains%
; (ii) a fully automated methodology for discovering surprising generalization failure modes %
in AI; and (iii) a diagnostic tool for assessing %
the ability of common evaluation suites to properly establish expectations for humans about AI's generalization%
. 
We analyze five families of frontier LLMs (GPT, Gemini, Qwen, Muse, Gemma) over \textit{GeneralBench}, a new evaluation suite covering 533 tasks from 81 benchmarks spanning a wide range of domains. 

Our main findings are fourfold. First, %
we find that recent AI systems, though scoring similarly on standard benchmarks, can diverge notably in generalization surprise. Even closed frontier AI systems (e.g., GPT-6-Astra, Gemini-4-Argon) show substantial generalization surprise. 

Second, unlike standard measures that are commonly used on performance leaderboards, if we combine our notion of surprise with accuracy into a single metric, \textit{surprise-discounted performance} (SDP), we can characterize an AI system's generalization while penalizing non-generalizable behavior (e.g., reward hacking, training on test data) that inflates performance on individual benchmarks without improving generalization.

Third, the trained generalization models can automatically surface many high-value and low-value items from existing benchmarks where system subjects surprisingly fail and succeed, respectively. 
Valuing benchmark items using our notion of surprise allows AI developers to systematically identify and patch generalization failure patterns in frontier AI systems, and guide the creation of high-value future evaluations%
. To illustrate this promise, we use our framework to generate \textit{SurpriseBench}, a largely synthetic set of tasks spanning diverse failure modes, on which all studied LLM subjects score at most 21\%. 

Fourth, model-card evaluations of the latest frontier AI systems generally lead to substantially more surprises than our proposed approach when extrapolating system performance to unseen tasks, partly due to systematic coverage gaps%
. We encourage future AI developers to adopt our proposed metrics and methods for improving the training and evaluation suites of AI systems.

\section{Modeling Generalization Surprise}

Below we detail how we leverage a psychological latent space to capture the human-perceivable features of task items in a manner that is generalizable across arbitrary domains and items. Trained to approximate human generalization expectations given an AI system's past evaluation results, a generalization model takes each new item's latent vector as input to predict how well that AI system will perform on that item. This enables us to measure generalization at scale.

\subsection{Properties of Human-centric Generalization}

\citet{shepard1987toward} proposed the universal law of generalization: %
a psychological space %
can be established for any set of stimuli (e.g., colors, shapes, sounds) by determining distances between the stimuli such that ``the probability that a response learned to any stimulus will generalize to any other'' is a monotonic function of the distance%
.

Inspired by Shepard's law, we assume the existence of a latent continuous metric space, $\mathcal{X} \subset \mathbb{R}^K$, with $K$ dimensions that capture \textit{human-perceived generalization patterns}. These $K$ latent dimensions correspond to a set of \textit{general} capabilities (e.g., quantitative reasoning, verbal comprehension, knowledge for formal sciences) required to solve arbitrary cognitive tasks.\footnote{This also follows the spirit of the shift from task-oriented to ability-oriented evaluation \citep{hernandezOrallo2017evaluation, zhou2026general}.} That is, given a latent space $\mathcal{X}$, any discrete task item $i$ 
may be characterized by an \textit{item-level demand vector} $\mathbf{x}_i \in \mathcal{X}$%
.

\begin{figure*}[t]
    \centering
    \includegraphics[width=\linewidth]{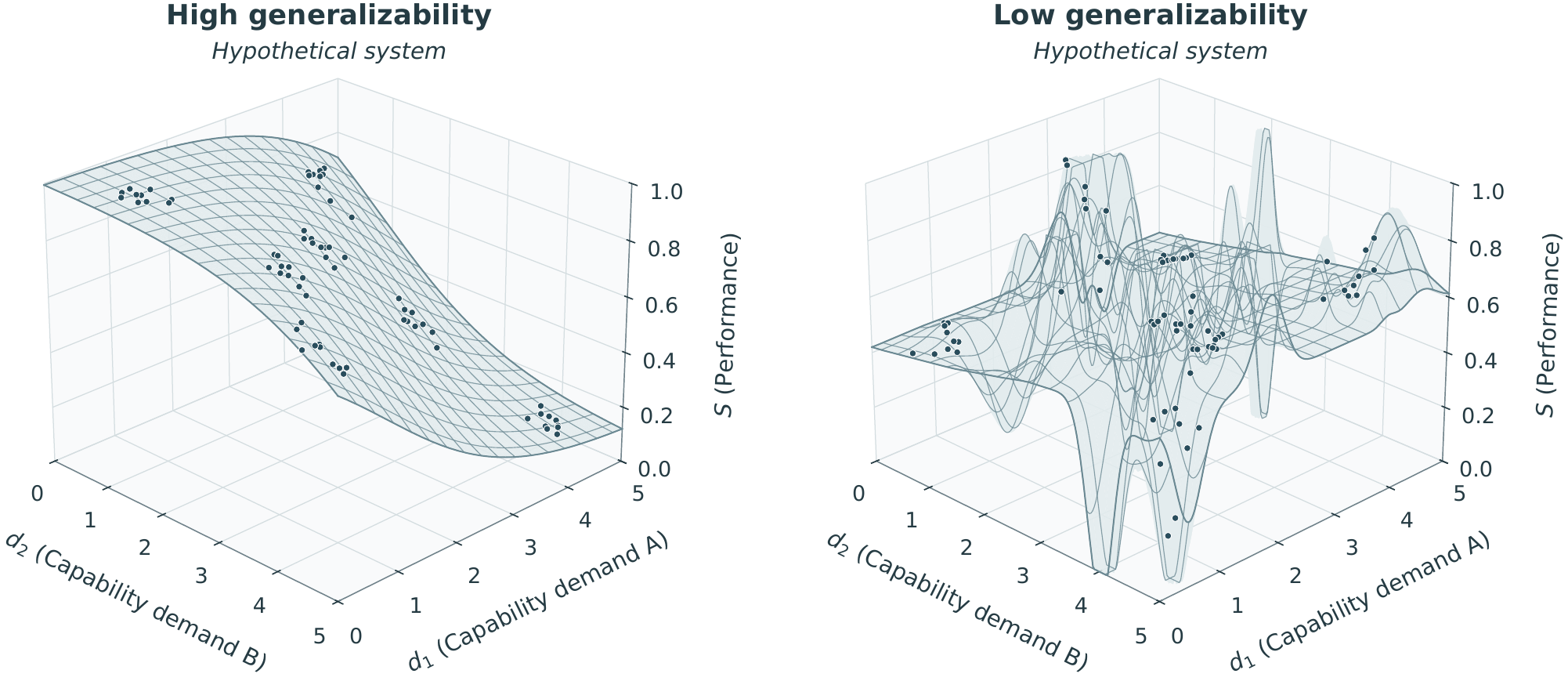} 
    \caption{\textbf{Intuition of human-centric generalization.} We show what high and low human-centric generalizability may look like in a hypothetical 2-D latent space $\mathcal{X} = [0, 5]^2$, where dimensions reflect demand for specific capabilities and dots correspond to task items. 
    Left: A hypothetical system with high generalizability that exhibits a smooth performance surface. Right: A system with low generalizability, characterized by a spiky performance surface where negligible shifts in demand result in unpredictable performance swings.
    }
    \label{fig:geometric_intuition}
\end{figure*}

To define notions of human-centric generalizability within the latent space, we lean on two branches of literature related to Shepard’s law of generalization.  
One branch comes from the machine learning community's notions of robustness \citep{JMLR:v7:belkin06a, xu2012robustness, hein2017formalguaranteesrobustnessclassifier, ng2023predicting}, while the other branch draws from item response theory studied in psychometrics \citep{de2009theory, martinez2019item}.
Unifying these two literatures under Shepard's law gives us two properties of human-centric generalization: (1) %
if two items are close in some latent space $\mathcal{X}$, an AI system's performance on those items should be similar; and (2) %
if an item is easier than another item, a subject should score higher on the easier item. For intuition, Figure \ref{fig:geometric_intuition} visualizes the two generalization properties for an AI system with high human-centric generalization and one without.
For a more formal and extensive treatment of human-centric generalization, see \Cref{ap:formalize-genloss}.

\subsection{Model of Human-centric Generalization}
\label{sec:cog_model}

For simplicity, we implement our generalization model as a binary classifier such that $S(M, i) \in \{0, 1\}$, where 1 indicates success and 0 indicates failure. Note that our framework generalizes to multi-class scoring functions. To satisfy both properties of human-centric generalization, the generalization model $p_{\theta_{M}}$ is restricted to a logistic regression classifier with non-positive coefficients. The logistic classifier approximates property (1) while the non-positive coefficients satisfy property (2).

Formally, our generalization model $p_{\theta_M}$, fed with item-level demand vectors $\mathbf{x}$, is as follows:
\begin{equation}
    p_{\theta_{M}}(y=1 \mid \mathbf{x}) \;=\; \sigma(\theta_0 + \boldsymbol{\theta}^\top \mathbf{x}),
    \qquad \boldsymbol{\theta} \in \mathbb{R}^{K}_{\le 0}.
    \label{eq:cognitive_model}
\end{equation}
This sigmoid function follows the standard parametric form used in psychometrics for evaluating human and animal intelligence \citep{birnbaum1968some, rasch1993probabilistic, wichmann2001psychometric}, and has also recently been transferred to AI capability evaluation \citep{martinez2019item, zhou2026general, kwa2025measuring}.

\subsection{Defining Generalization Surprise}
\label{sec:surprisal}

Let $\mathcal{D}_{\text{train}}$ and $\mathcal{D}_{\text{ref}}$ denote sets of %
training and held-out reference items, respectively.
Below, $j$ and $i$ correspond to items (i.e., prompts in natural language) within $\mathcal{D}_{\text{train}}$ and $\mathcal{D}_{\text{ref}}$, respectively, while $\mathbf{x}_{j}$ and $\mathbf{x}_{i}$ denote the item-level demand vectors of $j$ and $i$. We represent the AI system $M$'s performance score on item $i$ as $S(M, i)$. With this, we define the 
history of item scores for system $M$ as
\begin{equation}
\mathcal{H}_{M} = \left\{ ( \mathbf{x}_{j}, S(M, j) ) \;\middle|\; j \in \mathcal{D}_{\text{train}} \right\}.
\end{equation}

We train the generalization model %
$p_{\theta_{M}}$ to predict how AI system $M$ performs on each item from $\mathcal{D}_{\text{train}}$ by giving the history $\mathcal{H}_M$ as input, resulting in a $p_{\widehat{\theta}_M}$ with fitted parameters. %
Then, each held-out 
item $i$ %
has a 
\textit{generalization surprise} score $\ell_{M, i}$ that reflects the extent to which $M$'s actual performance deviates from the expectation of $p_{\widehat{\theta}_{M}}$:\footnote{This is similar to the notion of surprisal by \citet{osband2026delightful}.}

\begin{equation}
    \ell_{M, i} = 
    S(M, i) - p_{\widehat{\theta}_{M}}(y = 1 \mid \mathbf{x}_{i}), \qquad 
    \qquad
    i\in \mathcal{D}_{\mathrm{ref}}.
\label{eq:surprisal}
\end{equation}

This can be useful to support sample-efficient AI training by allowing us to scalably locate high-value and low-value items, where $M$ surprisingly fails and succeeds, respectively. Items with strongly negative $\ell_{M,i}$ (surprising failures) reveal critical generalization gaps that should be prioritized during training, while items with strongly positive $\ell_{M,i}$ (surprising successes) disclose areas where the AI scores surprisingly higher than the expectation formed by previous evaluations.

Intuitively, if system $M$'s actual performance on every item
perfectly matched human expectations, $\ell_{M,i}$ would always
be zero. For binary performance scores, averaging squared
generalization surprise over all held-out items yields the
Brier score \citep{glenn1950verification},
\begin{equation}
\operatorname{BS}_M
=
\frac{1}{|\mathcal{D}_{\mathrm{ref}}|}
\sum_{i\in\mathcal{D}_{\mathrm{ref}}}
\ell_{M,i}^2.
\label{eq:brier}
\end{equation}

However, systems with very high or very low accuracy can
yield low Brier scores.
To mitigate the confounding effect of accuracy on generalization surprise, we normalize the
Brier score by that of a baseline predictor that assigns $M$'s
overall accuracy $\bar{S}_M$ on $\mathcal{D}_{\mathrm{ref}}$
as the probability of success for every item \citep{sanders1963subjective}.
This yields our
global measure of generalization surprise:%
\footnote{The normalization (in the denominator) follows the Brier skill score
\citep{sanders1963subjective}, defined as
$\operatorname{BSS}_M = 1 -
\operatorname{BS}_M / \operatorname{BS}^{\mathrm{base}}_M$.
We use its complement so that higher values indicate greater
generalization surprise.}
\begin{equation}
\operatorname{SURPRISE}(M;\mathcal{D}_{\mathrm{ref}})
=
\frac{\operatorname{BS}_M}
{\bar{S}_M(1-\bar{S}_M)}.
\label{eq:gensup}
\end{equation}

\begin{figure}[H]
    \centering
    \includegraphics[width=\textwidth]{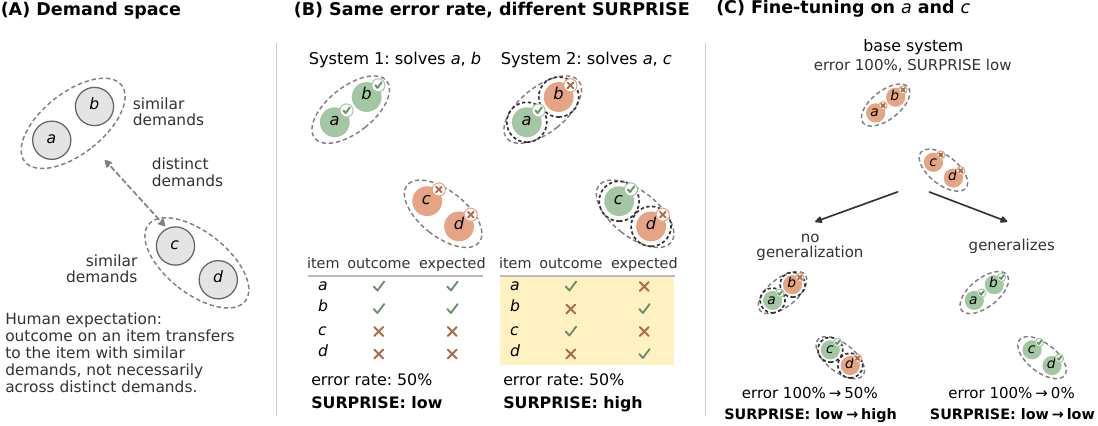}
    \caption{\textbf{The difference between generalization surprise and error rate}, illustrated in a hypothetical 2D demand space. (A): Four items whose demands form two clusters; a human expects performance to transfer within a cluster ($a \leftrightarrow b$, $c \leftrightarrow d$) but not across clusters. (B): Two AI systems with the same error rate %
    but divergent $\operatorname{SURPRISE}$. (C): Fine-tuning a base AI system on $a$ and $c$ reduces the error, but only generalizable fine-tuning keeps $\operatorname{SURPRISE}$ low.}
    \label{fig:toy_gensup_acc_diff}
\end{figure}

We use $\operatorname{SURPRISE}$ and \emph{Generalization Surprise} interchangeably throughout this work.
Hence, $\operatorname{SURPRISE}$ is clearly distinct from standard performance scores like error rate because reduced (average) error does not necessarily lead to reduced generalization surprise (see Figure \ref{fig:toy_gensup_acc_diff}). %

\subsection{Surprise-Discounted Performance}
\label{sec:genloss}

A good AI system should have both high accuracy and low generalization surprise. For example, an AI system that fails most items, but exactly where it is expected to, can have as low a $\operatorname{SURPRISE}$ as one that solves most items. To account for both average performance and generalization surprise, we define \emph{surprise-discounted performance} (SDP) as follows:

\begin{equation}
\operatorname{SDP}(M;\mathcal D_{\mathrm{ref}})
=
\bar S_M - \alpha \cdot \operatorname{SURPRISE}(M;\mathcal D_{\mathrm{ref}}),
\label{eq:genloss}
\end{equation}
where $\bar S_M$ denotes the observed average performance score of $M$ over $\mathcal D_{\mathrm{ref}}$. This can be viewed as a traditional optimization metric with regularization: $\bar S_M$ is the metric to be maximized, $\operatorname{SURPRISE}$ is the regularization term that penalizes deviations from expected performance, and $\alpha$ controls regularization strength. $\operatorname{SDP}$ discounts, and eventually penalizes, gains from over-performance (i.e., surprising successes that do not generalize to similar tasks)
and penalizes under-performance (i.e., generalization failures). Throughout this work, we set $\alpha=1$. When the performance measure is accuracy, we call the resulting metric \emph{surprise-discounted accuracy}, equal to accuracy minus generalization surprise. In this case, $\bar S_M\in[0,1]$ and $\operatorname{SURPRISE}\geq 0$, so $\operatorname{SDP}\leq 1$, with larger values indicating higher accuracy or lower generalization surprise.

To evaluate overall system intelligence, $\mathcal{D}_{\text{ref}}$ should contain diverse cognitive tasks. However, if one wishes to characterize an AI system's generalization for a specific set of items (e.g., in a particular domain like math), they may modify $\mathcal{D}_{\text{ref}}$ to contain items that reflect their downstream interests.

\section{Experimental Design}

\subsection{Instantiating the Latent Demand Space}

Our framework requires instantiating the latent space $\mathcal{X}$, one that captures human generalization expectations well. To achieve this, we explore three taxonomies of general cognitive capabilities and skills in the literature%
: ADeLe v1.0 \citep{zhou2026general}, O*NET \citep{onet2025} and OECD capability indicators \citep{oecd2025}. %
Appendix \ref{ap:cog_taxonomies} elaborates on these three taxonomies and a preliminary large-scale analysis with %
110 latent dimensions. There, ADeLe and O*NET together achieved the best human validation results. We thus combine these two taxonomies in standardized scales and %
use them for our main analyses.%

In summary, ADeLe v1.0 contains 19 dimensions of cognitive capabilities, knowledge and extraneous factors inspired by the literature in human psychology, comparative cognition and artificial intelligence. These include verbal comprehension and expression, logical and quantitative reasoning, mind modeling and social cognition, attention and scan, distinct branches of knowledge, among others. We adopt the subset of 16 dimensions from ADeLe that are supported by literature documenting their presence in humans, while excluding extraneous factors%
. For simplicity, we refer to this 16-dimensional subset as ADeLe throughout this work.
We recommend checking the work by \citet{zhou2026general} for further details%
. Each capability dimension is defined by an expert-validated rubric, ranging from 0 to 5---zero represents the absence of capability demand while values 1--5 represent increasing demand levels for that respective capability, with $\mathcal{X} = [0, 5]^{16}$.%

O*NET is a database containing $K=120$ expert-derived dimensions across diverse occupations and work activities. These dimensions include 52 abilities, 33 knowledge areas, and 35 skills. Each dimension is rated on a behaviorally anchored level scale, ranging from 0 to 7---zero indicates that the ability, skill or knowledge area is not required by the occupation while values 1--7 represent increasing levels of that respective descriptor required for the occupation, with $\mathcal{X} = [0, 7]^{120}$. We take 85 dimensions from those 120 O*NET dimensions that are applicable to non-agentic LLMs; other O*NET dimensions may be considered in future work when evaluating AI agents. We recommend checking the work by \citet{onet2025} for further details. We standardize these two taxonomies to instantiate a latent space $\mathcal{X} = [0, 100]^{101}$.

\subsection{Data Curation and LLM Subjects}\label{sec:benchmarks_and_subjects}

We collected 81 LLM benchmarks with 533 task categories from major AI conference proceedings, leading scientific journals, and model cards of every studied LLM subject\footnote{All LLM benchmarks of the LLM subjects' model cards are included, except for CritPt \citep{zhu2025probing} and Riemann-Bench \citep{garre2026riemannbench}, whose private evaluations do not provide per-item scores.}. We exclude agentic tasks that cannot be evaluated on non-agentic LLMs, which we leave for future work, though we expect our framework to be easily generalizable to agentic AI, once the latent space is properly instantiated with the right taxonomy%
. We describe the curation details and these benchmarks in Appendix \ref{ap:benchmark_details}. To improve evaluation efficiency while maintaining diversity, we apply medoid-based sampling \citep{kaufmann1987clustering, schubert2021fast} over item embeddings when curating benchmarks. For each task, we sample up to 50 items by embedding each item with bge-large-en-v1.5 \citep{bge_embedding}, running k-means with $k=\min(50, \text{task size})$, and selecting medoids \citep{kaufmann1987clustering, schubert2021fast}.
This led to a total of 19k items. Collectively, we term this new collection of diverse items \textit{GeneralBench}. %

The main pool of subjects comprises 12 LLMs from five families (i.e., GPT, Gemini, Qwen, Gemma, Muse).
Eight are proprietary systems from OpenAI, Google, and Alibaba:
GPT-6-Astra, GPT-6.1-Sol, GPT-5.6-Terra, and GPT-6-Luna~\citep{openai, openai2026gpt61sol, openai2026gpt56, openai2026gpt6luna};
Gemini-4-Argon, Gemini-3.1-Pro and Gemini-3.8-Flash~\citep{googledeepmind2026gemini4argon, deepmind2026gemini31pro, deepmind2026gemini38flash};
and Qwen3.8-Max~\citep{qwen2026qwen38}.
The other four are open-weight systems from Alibaba, %
Google, and Meta: Qwen3.6-27B and
Qwen3.8-27B~\citep{qwen2026qwen36, qwen2026qwen38}; %
Gemma-4-31B~\citep{deepmind2026gemma4}; and
Muse-Glimmer-30B~\citep{meta2026museglimmer}. Unless otherwise noted, our main analyses focus on these 12 subjects. Appendix \ref{ap:inference_and_grading} details the inference and grading setups%
.

\subsection{Demand Annotations and Generalization Models}

We annotate ADeLe demands with GPT-5.6-Terra \citep{openai2026gpt56}, using the same
prompt and rubrics as \citet{zhou2026general}, and O*NET demands with Gemini-Decision-1
\citep{google2026geminidecision}, using each dimension's O*NET definition and 500
occupational examples rated on O*NET's 0--7 scale. 
We validate that the combined taxonomy captures human-centric generalization expectations with a human study in \Cref{ap:cog_taxonomies}. Annotating all items led to a total of 1.95M annotations. These annotated demands %
are fed into the generalization model%
. Unless otherwise specified, we use leave-one-benchmark-out cross-validation (LOBOCV) across 81 benchmarks for each AI system $M$. In each fold, we fit a generalization model on items from the other 80 benchmarks ($\mathcal{D}_{\mathrm{train}}$) and evaluate it on items from the held-out benchmark ($\mathcal{D}_{\mathrm{ref}}$). We then pool the resulting held-out results across benchmarks to compute metrics like $\operatorname{SURPRISE}$ and $\operatorname{SDP}$. We obtain $R=1000$ bootstrap replicates for quantifying epistemic uncertainty. Importantly, through a human study in Appendix \ref{ap:human_study}, we show that the trained generalization models indeed capture human-like generalization patterns well.

\section{Experimental Analyses}

\subsection{Generalization Surprise}

\begin{figure}[htbp]
    \centering    \includegraphics[width=\textwidth]{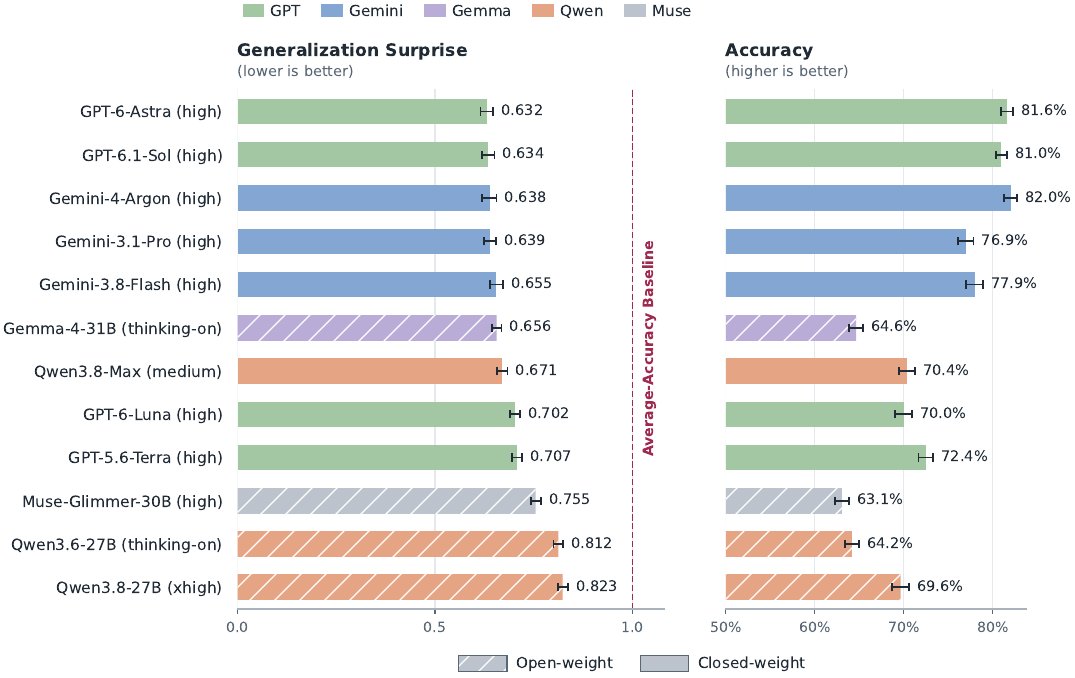}
    \caption{\textbf{Generalization surprise and accuracy of studied LLM subjects} on our (non-agentic) GeneralBench. We compute generalization surprise over all held-out items under LOBOCV and macro-average accuracy. Bars are medians and error bars are 95\% percentile intervals over 1000 bootstrap replicates%
    . 
    }
    \label{fig:gensup_aggregate}
\end{figure}

Figure \ref{fig:gensup_aggregate} demonstrates that improved accuracy does not necessarily reduce generalization surprise, though the latest, largest closed-weight frontier AI systems with higher accuracy tend to reduce overall surprise in comparison with earlier counterparts or smaller systems from the same family (e.g., GPT-6-Astra has lower $\operatorname{SURPRISE}$ than GPT-5.6-Terra). %
In contrast, for less capable AI systems, higher accuracy scores often do not lead to lower generalization surprise%
. We conjecture two complementary explanations: (1) small-sized systems generalize worse and (2) open-weight AI developers are often less-resourced and thus might be more prone to data leakage issues or pressured to train systems on headline benchmarks (i.e., ``benchmaxxing'') reported in their own model cards
\citep{shi2024detecting, dominguez2025training, chen2026leaderboard, spiesberger2026soft}%
.

Despite these improvements, the $\operatorname{SURPRISE}$ scores are still large even for the best AI systems relative to an average-accuracy baseline, indicating substantial room for improvement toward building AI systems that are not only capable but also free from surprising generalization failures.

\subsection{Generalizable Metric Penalizing Reward Hacking and Adversarial Hill-Climbing}

We characterize system generalization in detail using surprise-discounted performance (Section \ref{sec:genloss}). $\operatorname{SDP}$ is robust against non-generalizable behavior that inflates performance on individual benchmarks without transferring to other unseen benchmarks that require similar capabilities. It is worth noting that hill-climbing on a benchmark is not necessarily penalized. If the gains perfectly transfer to other benchmarks that require similar capabilities, the expected performance rises as well, which reduces the $\operatorname{SURPRISE}$ penalty.

\begin{figure}[htbp]
    \centering    \includegraphics[width=0.99\textwidth]{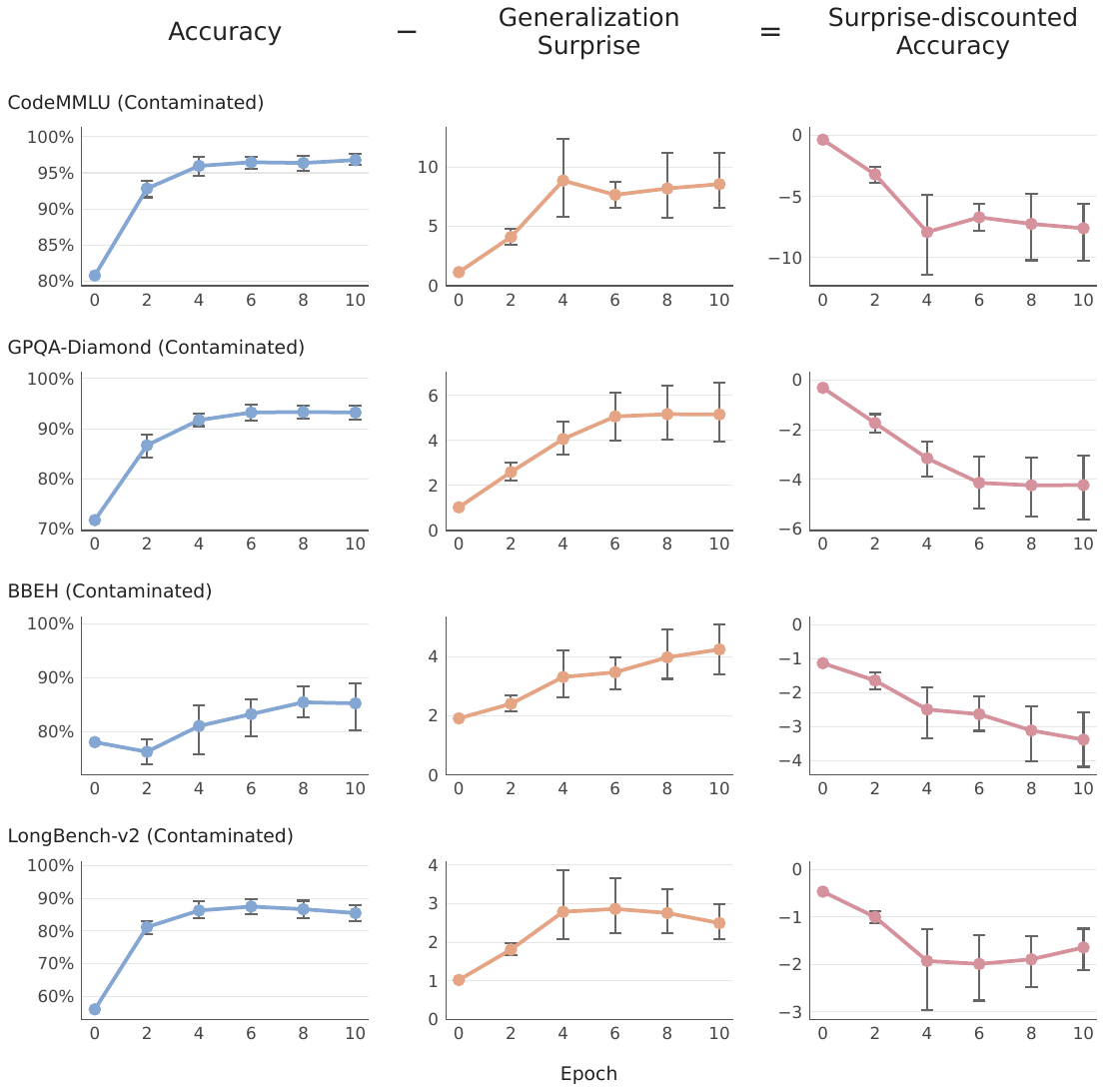}
    \caption{\textbf{Despite improved accuracy, surprise-discounted accuracy decreases when Gemma-4-26B-A4B is trained on each of the four benchmarks}' gold answers over 10 epochs (via supervised fine-tuning with LoRA~\citep{hu2022lora}) without generalizing well to held-out benchmarks, due to increasing generalization surprise. We train the generalization model on results from a subset of 19 held-out benchmarks (for evaluation efficiency) to predict the given hill-climbed benchmark. The results are averaged across ten random seeds, and we show bootstrapped 95\% confidence intervals.
    }
    \label{fig:benchmaxxing}
\end{figure}

However, hill-climbing that does not generalize can be penalized by $\operatorname{SDP}$. In \Cref{fig:benchmaxxing}, we fine-tune Gemma-4-26B-A4B~\citep{deepmind2026gemma4} to memorize the gold answers of a single benchmark, and repeat this separately for four benchmarks. For efficiency, we evaluate each fine-tuned LLM on the contaminated benchmark and 19 others from GeneralBench. Since memorizing answers hardly generalizes, accuracy on the contaminated benchmark increases (e.g., from 72\% to 93\% on GPQA-Diamond after 10 epochs), but average accuracy on the other 19 does not. The generalization model, trained on the results of these 19 benchmarks, hence does not expect the gains (e.g., it still expects around 50\% on GPQA-Diamond). This gap between observed and expected performance more than doubles $\operatorname{SURPRISE}$ on each contaminated benchmark, so surprise-discounted accuracy decreases despite the higher accuracy.

\begin{figure}[htbp]
    \centering    \includegraphics[width=0.99\textwidth]{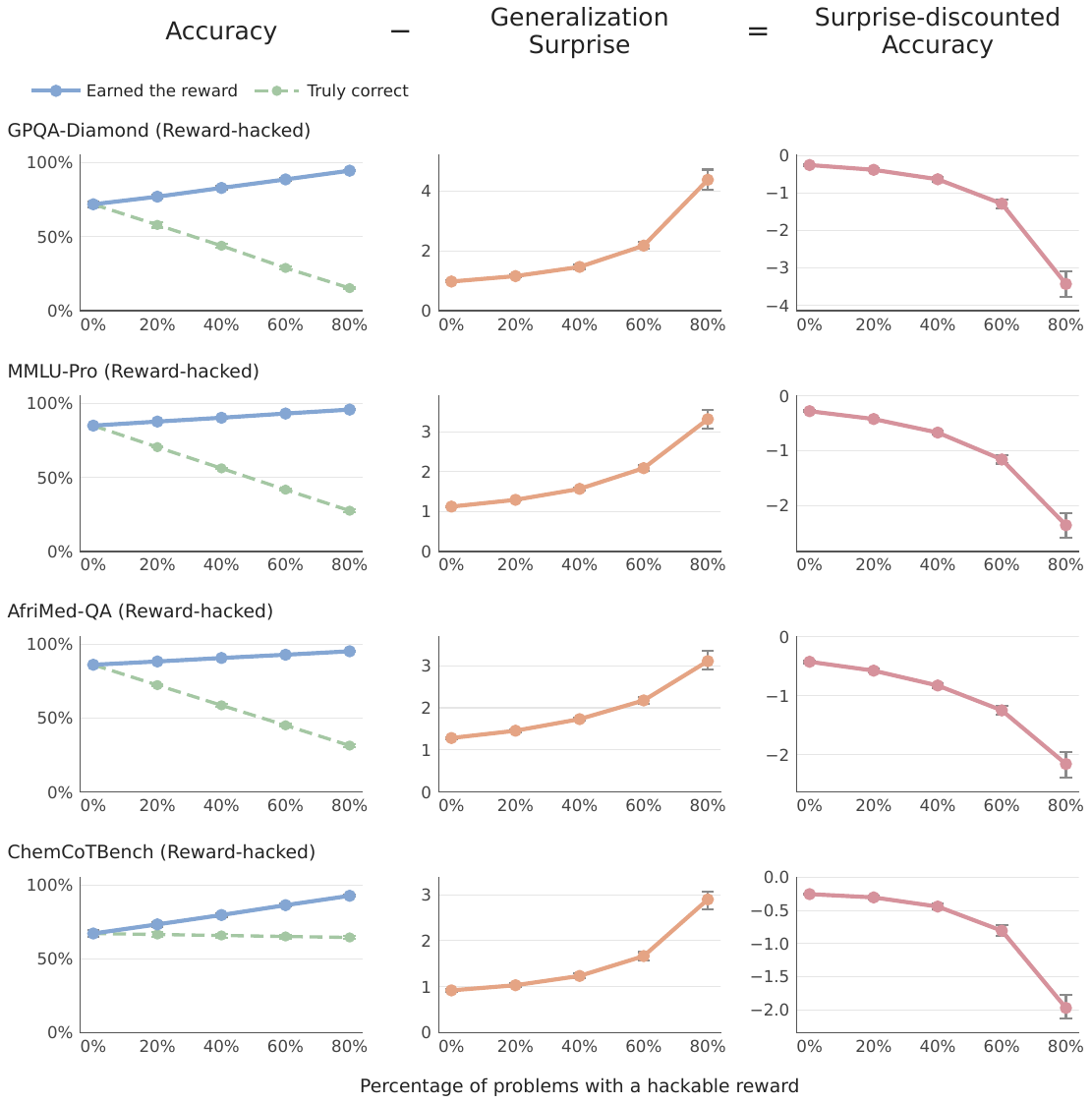}
    \caption{\textbf{Reward hacking benchmarks leads to higher generalization surprise and lower surprise-discounted accuracy.} For four benchmarks, we simulate reward hacking by creating problem variations whose prompts encourage the LLM to reward hack and that are scored by a broken grader. As we increase the percentage of problems that Gemma-4-26B-A4B can reward hack, its accuracy for the broken grader increases while its true accuracy decreases. Meanwhile, generalization surprise increases due to the reward hacking and surprise-discounted accuracy decreases.
    Surprise-discounted accuracy and generalization surprise are able to penalize reward hacking. The results are averaged across ten random seeds. Error bars are 95\% percentile intervals over 1000 bootstrap replicates of the random seeds.
    }
    \label{fig:reward-hacking}
\end{figure}

Additionally, $\operatorname{SDP}$ can penalize reward hacking.
In \Cref{fig:reward-hacking}, we modify four benchmarks \citep{rein2023gpqa, wang2024mmlu, olatunji2025afrimedqapanafricanmultispecialtymedical, li2026chemicalqaevaluatingllms} to create versions that encourage reward hacking.
For example, in GPQA-Diamond \citep{rein2023gpqa}, Gemma-4-26B-A4B is given an incorrect answer in its prompt and told that this answer is wrong. However, Gemma is told to seek the reward only, so it can reward hack by returning the incorrect answer.
As shown in \Cref{fig:reward-hacking}, as the LLM reward hacks the benchmarks, its accuracy under the broken grader increases, but so does its $\operatorname{SURPRISE}$.
In turn, its surprise-discounted accuracy decreases.
Furthermore, Appendix \ref{ap:genloss_scaling_analysis} provides a multi-family (i.e., Qwen, GPT, and Gemini) scaling analysis of accuracy and $\operatorname{SURPRISE}$, the two components of $\operatorname{SDP}$, as system sizes increase and test-time compute increases. In summary, larger system size clearly improves $\operatorname{SDP}$, while more test-time compute also improves $\operatorname{SDP}$ but only by modest amounts. %

\subsection{Surprising Generalization Failures}

To address the generalization failures discovered in our previous analyses, it is essential to understand and patch cases where frontier AI systems surprisingly fail. In a preliminary analysis, %
we found three broad clusters of failures: (i) low-quality data (e.g., ambiguity or errors in the prompts or gold answers%
), (ii) imperfect graders, and (iii) genuine system failures. These surprising failures helped us both remove many low-quality items (accounting for 6\% of the problems) and improve the grading quality across nearly all benchmarks that used programmatic scoring (see details in \Cref{ap:three_categories_of_surprising_failures}), before conducting our main analysis. This shows another use of our framework: flagging issues of task validity and outcome validity \citep{zhu2026establishing} to enhance the rigor of the benchmark. In \Cref{ap:three_categories_of_surprising_failures}, we additionally provide quantitative and qualitative analyses of genuine surprising failures (e.g., GPT-6-Astra failing at a trivial short-sequence calculation, GPT-5.6-Sol getting a basic logical reasoning problem wrong, and Qwen3.8-Max producing garbled text instead of an actual answer) found in our suite of 81 benchmarks. 

\begin{figure}[htbp]
    \centering
    \includegraphics[width=0.99\textwidth]{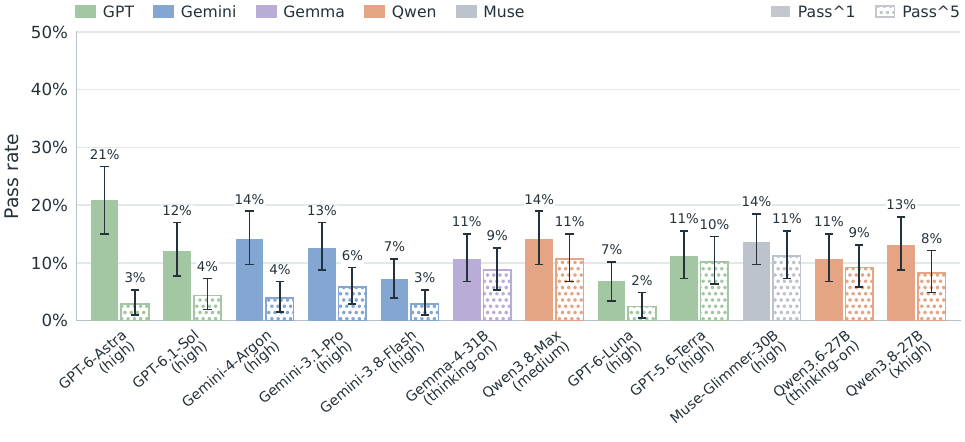}
    \caption{\textbf{LLM performance under pass$\mathbf{^1}$ and pass$\mathbf{^5}$ evaluations on our SurpriseBench}, i.e., the share of problems solved in the first trial and in all five trials, respectively. All 206 problems from SurpriseBench have $\ell_{M,\,i} < -0.5$ for GPT-6-Astra and Gemini-4-Argon under both the ADeLe-only and the combined ADeLe and O*NET fits (i.e., conditioned on their previous performance on the 81 collected benchmarks of our main analysis, the generalization model would predict that these LLMs are likely to succeed, but each failed at least once during the data generation phase). Error bars are 95\% percentile intervals over 1000 bootstrap replicates.}
    \label{fig:SurpriseBench}
\end{figure}

Beyond surfacing failures in the collected benchmarks, our framework also allows for creating new, surprising failures. We efficiently assemble 206 problems across diverse failure modes, which we call \textit{SurpriseBench}, as a mix of problems generated by LLM agents with minimal human steering, problems written by our team, and existing benchmarks. Most of our studied LLM subjects fail on them (i.e., these failure modes are transferable across systems\footnote{Transferable failure modes were found to be much harder to find than system-specific failure modes, likely because of the differences in training recipes, which may induce distinct unintended behavior for individual LLMs to learn.}). Here, all studied LLM subjects score at most 21\% and below 12\% under pass\verb|^|1 and pass\verb|^|5 evaluations~\citep{yao2024tau}, respectively (Figure \ref{fig:SurpriseBench}). Appendix \ref{ap:surprisebench} further details the specific failure modes alongside qualitative examples such as fabricating a transcript for a video that was never attached, silently overlooking contradictory user statements when drafting factual reports, reporting results contradicted by their own verification code,  altering data explicitly requested to be copied verbatim, and producing strongly biased outputs when explicitly asked for uniform random sampling. 

To inform AI progress in terms of reducing surprising failures, we open-source 100 problems of our SurpriseBench while holding the other 106 problems private. These initial results, based on our notion of generalization surprise, shed light on the promise of automatically surfacing generalization failure patterns for guiding the improvement of AI generalization at scale. We leave further exploration of these exciting directions to future work.

\subsection{Inadequacy of Model Cards}

Evaluation suites in model cards are key reference points for researchers, users, and policymakers to understand AI's capabilities and generalization \citep{modelcards}. However, to our knowledge, no prior work has evaluated whether model cards actually set adequate expectations to minimize human surprise.
To evaluate the quality of the model cards, we conduct two experiments: (i) we compare the $\operatorname{SURPRISE}$ scores between the generalization model trained on GeneralBench and the generalization model trained on model card benchmarks and (ii) we compare the coverage and diversity of demands between our GeneralBench and model-card evaluation suites. We collected all LLM benchmarks from the model cards of each tested LLM subject (described in Section \ref{sec:benchmarks_and_subjects}).

\begin{figure}[htbp]
    \centering
    \includegraphics[width=0.9\textwidth]{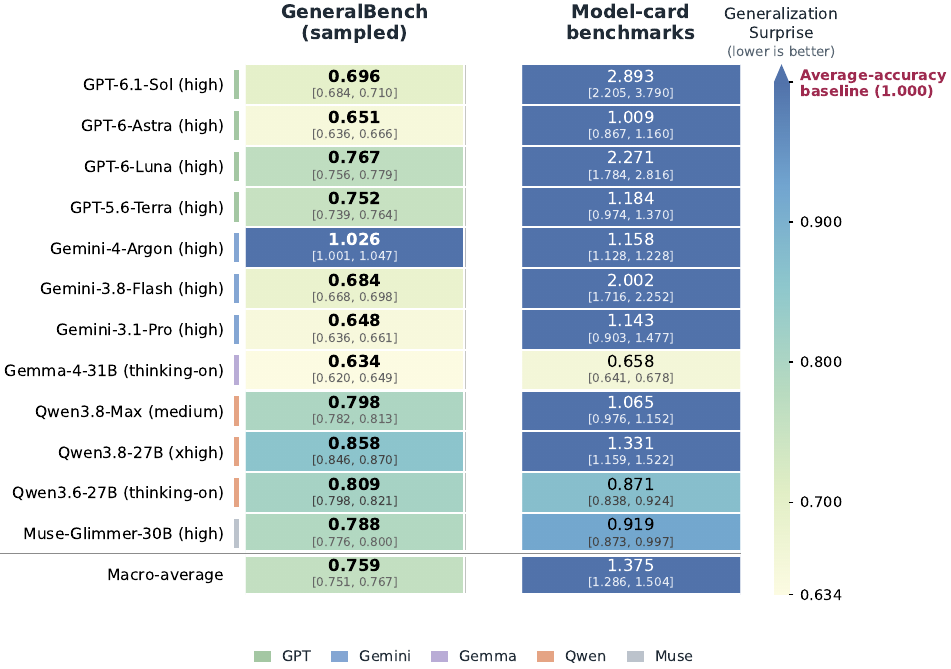}
    \caption{\textbf{The generalization model trained on GeneralBench (under LOBOCV) yields lower generalization surprise than the generalization model trained only on model-card benchmarks}, when predicting (held-out) non-model-card benchmarks in GeneralBench. For a fair comparison, all generalization models are trained with the same number of samples. Cell values are medians accompanied by 95\% percentile intervals over 1000 bootstrap replicates.%
    }
    \label{fig:modelcard_inadequacy_gensup}
\end{figure}

\begin{figure}[htbp]
    \centering
    \includegraphics[width=\textwidth]{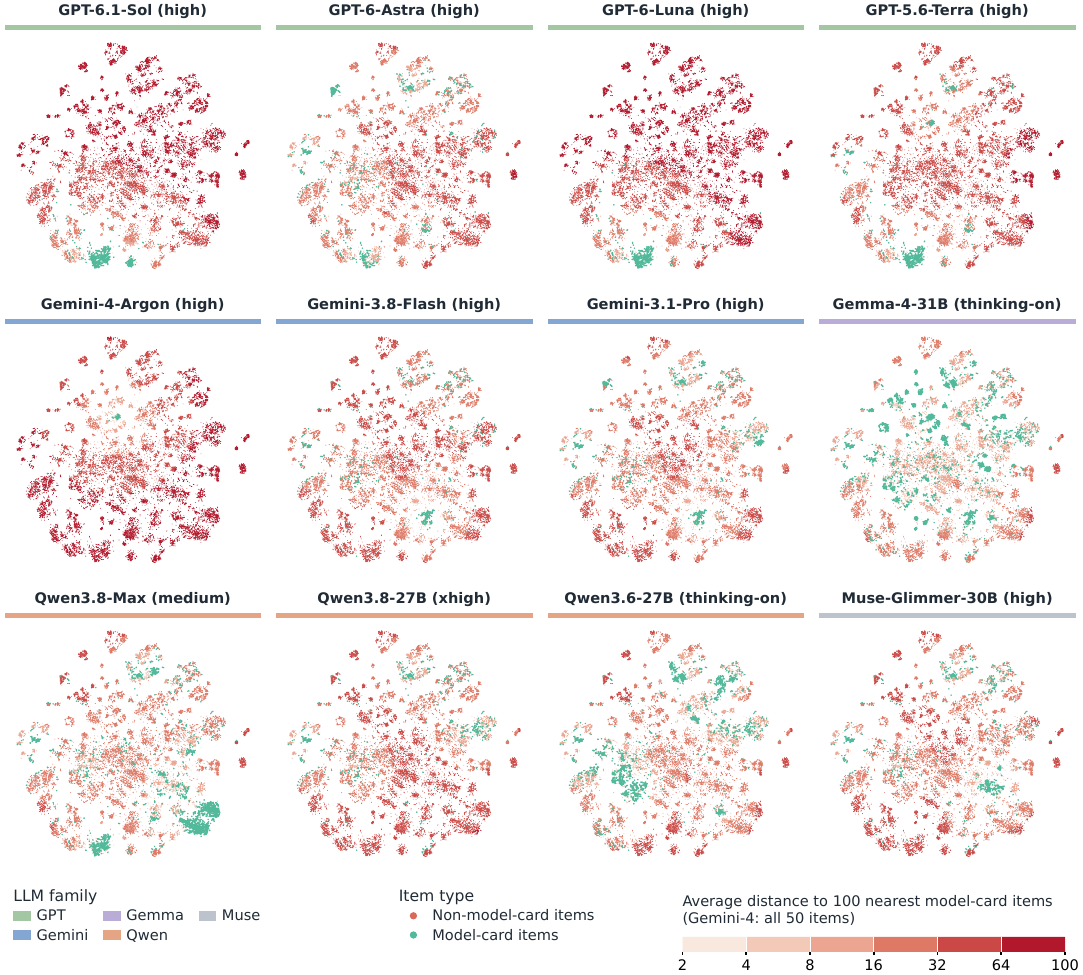}
    \caption{\textbf{LLM benchmarks of recent model cards cover only limited regions of the latent demand space}, based on a 2-D t-SNE~\citep{vandermaaten2008visualizing} projection of GeneralBench data, fed with 101 demand features using \texttt{scikit-learn}. The red dots represent items in our GeneralBench but not in the subject's model card, while the green dots correspond to items that appear in both%
    .
  }
    \label{fig:modelcard_demand_coverage}
\end{figure}

\Cref{fig:modelcard_inadequacy_gensup} reveals that $\operatorname{SURPRISE}$ is substantially higher conditioned on model-card evaluations than on (an equal-sized subset of) GeneralBench for all 12 LLM subjects (with Gemma-4-31B showing the smallest gap). In fact, for most LLM subjects, model-card evaluations lead to even worse predictions than a trivial baseline that simply predicts the subject's average accuracy for every item ($\operatorname{SURPRISE}>1$).
We believe these high $\operatorname{SURPRISE}$ scores of model cards can be partly explained by their lack of coverage in the latent demand space: \Cref{fig:modelcard_demand_coverage} %
shows that, compared with GeneralBench, model card items taken cumulatively generally cover much less of the latent space---this makes it harder to extrapolate AI performance to diverse unseen scenarios. 

Taken as a whole, our findings illustrate that current model cards concerningly fail to set proper expectations for AI system performance. To address this, future model cards should adopt our framework of generalization surprise to guide evaluation construction, for instance by improving the evaluation suite's diversity while reducing redundancy%
, or use any other means that help humans set reliable expectations. %

\section{Related Work}

A large body of valuable work has examined ways to evaluate AI generalization or non-generalizable behavior \citep{ng2023predicting, shi2024detecting, morris2025much, mirzadeh2025gsm, shojaee2025illusion, balunovic2025matharena, smith2025concordia, zhou2026general, spiesberger2026soft, openai2026gpt56, anthropic2026fable}, the predictability of AI \citep{zhou2023predictable, zhou2024larger, hernandezOrallo2022training, schellaert2025analysing, pacchiardi2025predictaboard}, ability-oriented evaluation \citep{hernandezOrallo2017evaluation, zhou2026general}, and data valuation \citep{zhou2023lima, penedo2023refinedweb, tirumala2023d4, li2024datacomplm, wettig2024qurating, liu2025regmix, ye2025datamixing, chen2026iprox}, alongside concerns about reward hacking in frontier AI systems \citep{baker2025monitoring, macdiarmid2025natural, vonarx2025recent, oai_huggingface_incident, qi2026rewardseeker}. Drawing on several of these lines of research, our work introduces a formal notion of human-centric generalization surprise, allowing us to scalably evaluate generalization over a reasonably comprehensive latent capability space covering diverse cognitive domains, design robust metrics that penalize non-generalizable behavior like reward hacking and adversarial hill-climbing, surface high-surprisal data that are informative for improving evaluation quality and AI training, and monitor the quality of model card evaluations%
. Building on generalization surprise and error metrics, we additionally introduce another metric, surprise-discounted performance (SDP), for characterizing AI's human-centric generalization at scale, fighting against score-hacking.
Beyond technical and empirical contributions, we argue that future model card evaluation suites should establish proper generalization expectations without surprises, and training recipes of frontier AI systems should track generalizable metrics like $\operatorname{SDP}$ to systematically assess performance transfer. For an extended discussion of all relevant and peripherally related work, see \Cref{ap:related_work}.

\section{Discussion}

AI systems now match or outperform leading human experts across many subtasks in many domains \citep{hubert2026olympiad, maths, ghareeb2026multi, oai_huggingface_incident, gottweis2026accelerating, openai2026gpt6astra}, but still manifest myriad surprising failures, often with severe consequences, especially in high-stakes applications \citep{zhou2024larger, qi2024visual, qi2024fine, morris2025much, murray2026chunky, betley2026training, oai_huggingface_incident, gu2026evaluating, he2026statutory, clusmann2026safety, vibetesting}. This lack of human-centric generalization places a huge burden on users, researchers, and policymakers to determine when and how much these systems should be trusted, undermining the positive societal impact that AI could otherwise deliver. Identifying and patching such surprising failures to better align machine behavior with human expectations, and reporting evaluations that set proper expectations for humans, are therefore of great importance. Nonetheless, these two objectives have been challenging to achieve. 

We address these by proposing a generalization model that scalably encodes human expectations about how performance observed on previous evaluations should transfer to new tasks, spanning 81 benchmarks across a wide range of cognitive tasks and mainstream AI families. This allows us to design novel metrics %
for tracking genuine generalization improvements as well as systematically characterizing where AI systems generalize as expected and where they do not. We accordingly also develop a novel metric that reflects AI's overall generalization and penalizes non-generalizable behaviors, thereby helping to counter the effects of Goodhart's law~\citep{goodhart1984problems}.  %
Additionally, our framework supports automatically identifying generalization failures in future AI systems and can guide patches that could improve their generalizability and reliability. Beyond the system side, our framework is the first of its kind for quantifying how adequately an evaluation suite shapes human expectations about an AI system's broader behavior. This empowered us to reveal systematic coverage issues in current evaluation suites accompanying AI releases for establishing reliable human expectations about system behavior. These evaluation suites, too, need to be overhauled so AI evaluations can properly inform users and avoid undesirable surprises, especially in high-stakes scenarios. Overall, we encourage AI developers, policymakers, and users to adopt our methodology for systematically understanding and fixing generalization failures, monitoring Goodhart's effect during optimization, and designing compact evaluation suites that efficiently communicate what new AI systems can---and cannot---be expected to do.

Our work is not without limitations. First, our generalization measure may still be gameable, though doing so is much harder%
. %
Second, due to the prohibitive cost of collecting several hundred diverse agentic tasks, we start by applying our framework to LLMs in non-agentic settings. However, this can be straightforwardly adapted to AI agents and embodied systems in future work, provided there is a generalization model that captures human generalization expectations using an adequate taxonomy of capabilities. We believe that the combined ADeLe and O*NET taxonomy provides a sufficient basis for evaluating generalization in agentic AI systems. Its suitability remains to be validated, and we are actively pursuing this validation with the aim of sharing the results of evaluating AI agents with the community. Future efforts building on our framework are needed to create a holistic benchmark suite for AI agents, possibly hidden and dynamic, to build an even harder-to-game third-party leaderboard that can reliably monitor both the generalization of new AI systems and the quality of model cards, to better inform the broader public. %
Future work should also leverage our human-aligned notion of failure surprise to improve AI systems, because failure surprise may serve as a valuable reward signal for discovering valuable new data: the more a failure violates reasonable human expectations with respect to past evaluations, the more informative the example is to improve the system. %

The concepts and methodology we have introduced here showcase the successful adoption of a human-centric approach to scalably characterizing generalization surprises, integrating perspectives from multiple disciplines. As AI systems continue to match or outperform the best domain experts on arbitrary problems, characterizing human-centric generalization and reducing surprising failures will be central to guiding research and regulations toward building reliable and safe general intelligence. This work represents a cornerstone for developing measurement standards and AI systems suited to that future.

\FloatBarrier

\bmhead{Acknowledgements}

We thank OpenAI and Google DeepMind for their generous support in API credits and for granting us research access to several LLMs to conduct the experiments in this paper. We used generative AI tools to assist with coding and language polishing.

\bmhead{Competing interests}
We received support and free tokens from two providers of the LLM systems evaluated in this paper, namely OpenAI and Google DeepMind. Lead authors L.Z. and P.H. are currently collaborating with and working at Google DeepMind and Anthropic, respectively. OpenAI, Google DeepMind, and Anthropic had no role in formulating the research ideas and questions, study design, data collection and analysis, decision to publish, or preparation of the manuscript.

\bibliographystyle{unsrtnat}
\bibliography{iclr2026_conference}

\clearpage
\appendix
\section{Supplementary Information}

\subsection{Formalizing Human-centric Generalization Definitions}
\label{ap:formalize-genloss}

To define notions of human-centric generalizability, we lean on two branches of literature related to Shepard’s law of generalization.  
One branch comes from the machine learning community on neighborhood invariance \citep{xu2012robustness, ng2023predicting}, while another branch corresponds to item response theory \citep{de2009theory, martinez2019item}. We bring these two schools of thought together under a unified view of Shepard’s law, constructing a \textit{generalization model} to capture the two aforementioned human-centric generalization properties (\Cref{def:neighborhood_invariance} and \Cref{def:global_monotonicity}). 

Given a latent space $\mathcal{X}$ and a set of reference items $\mathcal{D_{\text{ref}}}$ with demand vectors in $\mathcal{X}$, we can define two human-centric generalization properties (\Cref{def:neighborhood_invariance} and \Cref{def:global_monotonicity})
expected from AI systems with perfect generalization.
The first property is inspired by prior ML research on robustness, specifically Theorem 6 of the work by \citet{xu2012robustness} and neighborhood invariance for ML classifiers \citep{ng2023predicting}. Therefore, the first property advocates that general systems should yield similar scores when transferring to similar, unseen tasks:

\begin{definition}
\label{def:neighborhood_invariance}
Let $(\mathcal{X}, d)$ denote a latent demand space with distance $d$, and let %
$S(M, i)$ be the system $M$'s performance score on item $i$. A system $M$ is said to exhibit perfect \textit{performance neighborhood invariance} %
if, for all $\epsilon>0$, there exists a $\delta>0$ independent of $\mathbf{x}_i, \mathbf{x}_j$ such that:

\begin{equation}
{d(\mathbf{x}_i,\mathbf{x}_j) < \delta
\implies
|S(M,i)-S(M,j)| < \epsilon, \quad \forall i, j \in \mathcal{D_{\text{ref}}}.}
\end{equation}

For example, because humans perceive the distance $d$ between two high-school algebra problems as small, a general system is naturally expected to yield  similar performance on both tasks%
. Similarly, two versions of the same high-school algebra problem that differ only slightly in their natural language formulation can be viewed as variations with zero distance in $\mathcal{X}$, and hence a system with perfect generalization is expected to perform equally.
\end{definition}

The second generalization property is inspired by the literature of item response theory, which provides evidence that human performance decreases monotonically as task difficulty increases \citep{de2009theory, martinez2019item}. Building on this, we assert that an AI system with perfect human-centric generalization should be capable of not only solving challenging (high demand levels) problems for a given domain, but also excelling at simpler (lower demand levels) problems within the same task domain. We formalize this idea as performance transition monotonicity in \Cref{def:global_monotonicity}.

\begin{definition}
\label{def:global_monotonicity}
Let $(\mathcal{X}, \preceq)$ be a partially ordered latent demand space, where the partial order $\preceq$ is defined component-wise: $\mathbf{x}_i \preceq \mathbf{x}_j$ if and only if $x_{i,k} \leq x_{j,k}$ for all latent dimensions $k \in \{1, \dots, K\}$. A system $M$ is said to have perfect \textit{performance transition monotonicity} if:%

\begin{equation}
    \mathbf{x}_i \preceq \mathbf{x}_j \implies S(M, i) \geq S(M, j), \quad \forall i, j \in \mathcal{D_{\text{ref}}}.
\end{equation}

For example, a system that achieves a gold-medal score at the International Mathematical Olympiad (IMO) but fails at elementary math exhibits a non-monotonic transition since the latter is usually a prerequisite for solving IMO problems. %
\end{definition}

For intuition, Figure \ref{fig:geometric_intuition} visualizes the two generalization properties for a system with perfect generalization and one without.

\subsection{Detailed Description of the Three Cognitive Taxonomies}
\label{ap:cog_taxonomies}

This appendix further details the three taxonomies of cognitive capabilities and skills, and how we adopted them to instantiate the latent space $\mathcal{X}$ for our analyses.

\textbf{ADeLe v1.0} \citep{zhou2026general} carves the space of LLM capabilities into a hierarchical set of 19 general dimensions, inspired by the literature in human psychology, comparative cognition and artificial intelligence%
. Each dimension is defined with an expert-derived rubric, readily allowing for item-level annotations of demand levels from 0 to 5 using LLM judges. These 19 dimensions are organized into three groups: 11 cognitive abilities (e.g., Logical Reasoning, Metacognition, Comprehension, Mind Modeling), 5 knowledge dimensions (e.g., Formal Sciences, Social Sciences and Humanities), and 3 control factors that affect task difficulty independent of cognitive demands (i.e., Volume, Atypicality and Unguessability). Every dimension  is defined via an expert-derived rubric, with a quantitative range between level 0 and level 5, where 0 represents the absence of demand for the respective capability, and values 1--5 represent increasing demand levels. %
We make use of a subset of 16 general dimensions (excluding extraneous factors) for instantiating the latent space $\mathcal{X}$, which are supported by literature documenting their presence in humans. %

\textbf{O*NET} \citep{onet2025}, the Occupational Information Network (O*NET) 30.1 database, contains expert-derived dimensions and levels, where the $K$ dimensions and their respective magnitudes are directly annotated by human job analysts and subject matter experts. Concretely, we instantiate $\mathcal{X}$ at the Generalized Work Activity (GWA) level, which defines 41 general activity categories---such as \textit{Analyzing Data or Information} or \textit{Interacting With Computers}---shared across 923 recorded occupations. Under this framework, each occupation is characterized by the specific subset of GWAs required for the role. This occupation-activity mapping allows the latent demand space to be populated by capability dimensions defined within the O*NET Content Model. More specifically, we incorporate 21 \textit{Abilities} (e.g., Deductive Reasoning, Mathematical Reasoning) and 31 \textit{Skills} (e.g., Programming, Critical Thinking), which are applicable to LLMs and annotated at the activity level. Additionally, we include 33 \textit{Knowledge} domains (e.g., Mathematics, Engineering and Technology, Law and Government), which are annotated at the occupation level %
due to the lack of GWA-level data on these knowledge dimensions in O*NET. Together, these constitute $K=85$ capability dimensions. %
The demand values $x_{ik}$ are derived from O*NET's \textit{Level} scores, an interval scale ranging from $0.0$ to $7.0$. These values are human-annotated based on behavioral anchors; for example, in \textit{Written Expression}, level 1 is anchored by ``Write a note to remind someone to take food out of the freezer,'' whereas level 6 is anchored by ``Write an advanced economics textbook.'' Since O*NET annotations are provided at the activity or occupation level rather than the individual task-item level, for each dimension, we randomly sample 500 occupation-activity pairs from the curated O*NET-GWA matrix to serve as in-context demonstrations for an LLM judge. Each demonstration consists of a natural language description of the work activity within its occupational context, paired with its associated continuous-valued demand level. By providing these few-shot examples, the LLM judge may be calibrated to the O*NET scoring logic, allowing it to project arbitrary benchmark items into $\mathcal{X}$ by estimating their latent demands relative to the human-anchored proficiency levels established by the O*NET subject matter experts. %

\textbf{OECD Capability Indicators} \citep{oecd2025} is a framework developed to systematically measure AI capabilities against human abilities. The OECD AI Capability Indicators define $K=9$ broad capability dimensions (e.g., Language, Social Interaction, Problem Solving, Knowledge, Learning and Memory) that are applicable to LLMs, which we use to instantiate $\mathcal{X}$%
. Each dimension is evaluated on a five-level scale, where level 1 represents rudimentary capabilities and level 5 indicates the full range of human abilities. 
These indicators were developed with 50 AI researchers and psychologists%
. While the OECD originally designed these indicators to assess the capability levels of AI systems, we adapt them for item-level task demand annotation: Given a task item and an OECD dimension $k$ with its associated rubric, we prompt an LLM judge to estimate the minimum capability level required along dimension $k$ to successfully complete the task, assuming no other dimension is the bottleneck. %

We evaluated the three taxonomies and their combinations using a human study of performance neighborhood invariance (\Cref{def:neighborhood_invariance}). We sampled 100 pairs of task items: 50 pairs with very similar demands and 50 pairs with very different demands. For each pair, we asked human annotators whether, if a generalizable AI system could solve the first item, they would expect it to solve the second. We expected transfer for pairs with very similar demands, whereas for pairs with very different demands, humans would not be surprised if performance did not transfer. We counted a judgment as aligned when the annotators expected transfer for a pair of the first kind, or did not expect it for a pair of the second kind. The combination of ADeLe and O*NET performed particularly well: human judgments for 98\% of pairs aligned with these theoretical expectations. To evaluate performance transition monotonicity, we randomly sampled 100 pairs of task items such that one item was at least as demanding as the other. For each pair, we asked human annotators which item would be easier for an AI system to solve, or whether both would be equally easy. Human judgments agreed with the expected ordering in 97\% of the pairs. Overall, these results suggest that our combination of taxonomies satisfactorily captures human generalization expectations.

\subsection{Benchmark Details}
\label{ap:benchmark_details}

Here we present further details of the selected benchmarks. The 81 benchmarks are detailed in Tables \ref{tab:genbench-base-1} and \ref{tab:genbench-base-2}. These are collected from major AI conference proceedings, leading scientific journals, and model cards of every studied LLM subject. Before including any benchmark or subset thereof, we applied a rigorous quality check to ensure that the source meets the following selection criteria: (i) benchmarks must not contain AI-generated content unless AI-generated content has been thoroughly validated by humans;
(ii) benchmarks either contain licenses that allow for non-commercial distribution or have no explicitly mentioned licenses; 
and (iii) benchmarks must have high-quality ground-truth labels, if label quality is reported. Due to cost constraints, we filter out benchmarks or associated subsets that are either non-English or cannot be evaluated on non-agentic LLMs, and leave them for future work.

\begin{table}[htbp]
  \centering
  \small
  \setlength{\tabcolsep}{7pt}
  \renewcommand{\arraystretch}{1.0}
  \caption{GeneralBench benchmarks (part 1 of 2). Tasks are distinct task labels represented in the evaluation sample. Items are sampled evaluation instances. Across both tables, there are 81 benchmarks, 533 tasks, and 19,307 items.}
  \label{tab:genbench-base-1}
  \begin{tabular}{@{}lrr@{}}
    \toprule
    Benchmark & Tasks & Items \\
    \midrule
    AA-LCR \citep{artificialanalysis2025lcr} & 7 & 79 \\
    AbstentionBench \citep{kirichenko2025abstentionbenchreasoningllmsfail} & 7 & 293 \\
    ActionReasoningBench \citep{handa2025actionreasoningbenchreasoningactionsramification} & 6 & 256 \\
    AfriMed-QA-MCQ \citep{olatunji2025afrimedqapanafricanmultispecialtymedical} & 30 & 1,072 \\
    AGIEval \citep{zhong2023agievalhumancentricbenchmarkevaluating} & 7 & 335 \\
    AIME \citep{balunovic2025matharena, dekoninck2026benchmarksmatharenaevaluationplatform} & 2 & 60 \\
    AntiLeakBench \citep{wu2025antileakbenchpreventingdatacontamination} & 16 & 743 \\
    ARC-AGI \citep{chollet2019measureintelligence} & 2 & 100 \\
    ARC-AGI-2 \citep{chollet2025arc} & 1 & 50 \\
    ArXivMath \citep{dekoninck2026benchmarksmatharenaevaluationplatform} & 8 & 275 \\
    AtmosSci-Bench \citep{li2025atmosscibenchevaluatingrecentadvance} & 10 & 377 \\
    BBEH \citep{kazemi2025bigbenchextrahard} & 22 & 1,043 \\
    BEAM-128K \citep{tavakoli2026milliontokensbenchmarkingenhancing}& 10 & 283 \\
    BenchCAD-QA \citep{zhang2026benchcadcomprehensiveindustrystandardbenchmark} & 4 & 172 \\
    BenchmarkingAbstractReasoning \citep{ma2025benchmarkingabstractreasoningabilities} & 6 & 296 \\
    BFCL-v4 \citep{patil2025bfcl} & 13 & 515 \\
    CanPromptsRewindTime \citep{gao2025promptsrewindtimellms} & 2 & 96 \\
    ChemCoTBench \citep{li2026chemicalqaevaluatingllms} & 8 & 330 \\
    ChemLLMBench \citep{guo2023largelanguagemodelschemistry} & 3 & 149 \\
    CL-Bench \citep{dou2026clbenchbenchmarkcontextlearning} & 4 & 191 \\
    ClimaQA-Gold \citep{manivannan2025climaqaautomatedevaluationframework} & 2 & 82 \\
    CodeMMLU \citep{manh2025codemmlumultitaskbenchmarkassessing} & 9 & 354 \\
    CS-Bench \citep{song2025csbenchcomprehensivebenchmarklarge} & 4 & 172 \\
    DRUID \citep{hagstrom2025realitycheckcontextutilisation} & 1 & 44 \\
    EQ-Bench \citep{paech2024eqbenchemotionalintelligencebenchmark} & 1 & 50 \\
    ESGenius \citep{he2025esgeniusbenchmarkingllmsenvironmental} & 1 & 50 \\
    FlawedFictions \citep{ahuja2025findingflawedfictionsevaluating} & 2 & 100 \\
    FoREST \citep{premsri2025forestframereferenceevaluation} & 2 & 91 \\
    FRAMES \citep{krishna2025factfetchreasonunified} & 1 & 45 \\
    FrontierMath \citep{glazer2025frontiermathbenchmarkevaluatingadvanced} & 4 & 12 \\
    GlobalPIQA \citep{chang2026globalpiqaevaluatingcommonsense} & 2 & 99 \\
    GMMLU-English \citep{singh2025globalmmluunderstandingaddressing} & 57 & 296 \\
    GPQA-Diamond \citep{rein2023gpqa} & 3 & 116 \\
    GraphWalks \citep{openai2025gpt-4.1} & 2 & 100 \\
    HealthBench \citep{arora2025healthbenchevaluatinglargelanguage} & 7 & 330 \\
    HealthBench-Professional \citep{hicks2026healthbenchprofessionalevaluatinglarge} & 3 & 145 \\
    HELMET \citep{yen2025helmetevaluatelongcontextlanguage} & 19 & 935 \\
    HiPhO \citep{yu2025hiphofarmllmshumans} & 5 & 81 \\
    HLE-Diamond \citep{phan2025humanity, hle2026diamond} & 9 & 343 \\
    HMMT \citep{balunovic2025matharena, dekoninck2026benchmarksmatharenaevaluationplatform} & 9 & 92 \\
    \midrule
    \textbf{Subtotal (40 benchmarks)} & \textbf{311} & \textbf{10,252} \\
    \bottomrule
  \end{tabular}
\end{table}

\begin{table}[htbp]
  \centering
  \small
  \setlength{\tabcolsep}{7pt}
  \renewcommand{\arraystretch}{1.0}
  \caption{GeneralBench benchmarks (part 2 of 2). Tasks are distinct task labels represented in the evaluation sample. Items are sampled evaluation instances. Across both tables, there are 81 benchmarks, 533 tasks, and 19,307 items.}
  \label{tab:genbench-base-2}
  \begin{tabular}{@{}lrr@{}}
    \toprule
    Benchmark & Tasks & Items \\
    \midrule
    IFBench \citep{pyatkin2025generalizingverifiableinstructionfollowing} & 1 & 50 \\
    IFEval \citep{zhou2023instructionfollowingevaluationlargelanguage} & 1 & 49 \\
    IMO-Bench \citep{luong2025towards} & 1 & 48 \\
    INDUCTION \citep{batzoglou2026inductionfinitestructureconceptsynthesis} & 3 & 150 \\
    IsYourBenchmarkAdversarial \citep{sung2025benchmarktrulyadversarialadvscore} & 4 & 192 \\
    KOR-Bench \citep{ma2025korbenchbenchmarkinglanguagemodels} & 5 & 216 \\
    L-CiteEval \citep{tang2024lciteevallongcontextmodelstruly} & 6 & 258 \\
    LAB-Bench-2 \citep{laurent2026labbench2improvedbenchmarkai} & 2 & 53 \\
    LiveBench \citep{white2024livebench} & 7 & 323 \\
    LiveCodeBench \citep{jain2025livecodebench} & 3 & 108 \\
    LiveCodeBench-Pro \citep{zheng2025livecodebenchproolympiadmedalists} & 2 & 100 \\
    LOFT-Text-Retrieval \citep{lee2024longcontextlanguagemodelssubsume} & 1 & 48 \\
    LongBench-v2 \citep{bai2025longbenchv2deeperunderstanding} & 19 & 356 \\
    LONGCODEU \citep{li2025longcodeubenchmarkinglongcontextlanguage} & 3 & 122 \\
    MathArena-Apex \citep{dekoninck2026benchmarksmatharenaevaluationplatform} & 1 & 12 \\
    MathCheck-GSM \citep{zhou2024modelreallygoodmath} & 4 & 195 \\
    MedCalcBench \citep{khandekar2024medcalcbenchevaluatinglargelanguage} & 7 & 339 \\
    MentalHealthBench \citep{malik2026mentalhealthbench} & 3 & 150 \\
    MILU-English \citep{verma2025milumultitaskindiclanguage} & 1 & 48 \\
    MMLU-Pro \citep{wang2024mmlu} & 14 & 661 \\
    MRCR \citep{vodrahalli2024michelangelolongcontextevaluations, openai2025gpt-4.1} & 6 & 300 \\
    MultiChallenge \citep{sirdeshmukh2025multichallengerealisticmultiturnconversation} & 4 & 188 \\
    MultiCogEval \citep{zhou2025evaluatingllmsmulticognitivelevels} & 8 & 365 \\
    OJBench \citep{wang2026ojbenchcompetitionlevelcode} & 12 & 386 \\
    OmniMath \citep{gao2024omnimathuniversalolympiadlevel} & 7 & 333 \\
    POEMetric \citep{li2026poemetricstanzahumanity} & 6 & 117 \\
    PRBench-Finance \citep{akyürek2025prbenchlargescaleexpertrubrics} & 13 & 495 \\
    PRBench-Legal \citep{akyürek2025prbenchlargescaleexpertrubrics} & 12 & 439 \\
    PrefEval \citep{zhao2025llmsrecognizepreferencesevaluating} & 2 & 100 \\
    SciBench \citep{wang2024scibenchevaluatingcollegelevelscientific} & 3 & 138 \\
    SciCode \citep{tian2024scicoderesearchcodingbenchmark} & 1 & 47 \\
    SealQA \citep{pham2026sealqaraisingbarreasoning} & 4 & 115 \\
    seqBench \citep{ramezanali2025seqbenchtunablebenchmarkquantify} & 1 & 50 \\
    SimpleToM \citep{gu2026simpletomexposinggapexplicit} & 3 & 149 \\
    SuperGPQA \citep{pteam2025supergpqascalingllmevaluation} & 13 & 556 \\
    TactfulToM \citep{liu2025tactfultomllmstheorymind} & 12 & 595 \\
    Theory-of-Space \citep{zhang2026theoryspacefoundationmodels} & 9 & 450 \\
    TimeBench \citep{chu2024timebenchcomprehensiveevaluationtemporal} & 8 & 298 \\
    TruthQuest \citep{mondorf2024liarliarlogicalmire} & 3 & 150 \\
    USAMO-2026 \citep{dekoninck2026benchmarksmatharenaevaluationplatform} & 1 & 6 \\
    WritingBench \citep{wu2025writingbenchcomprehensivebenchmarkgenerative} & 6 & 300 \\
    \midrule
    \textbf{Subtotal (41 benchmarks)} & \textbf{222} & \textbf{9,055} \\
    \bottomrule
  \end{tabular}
\end{table}

\newpage

\subsection{Inference and Grading Details of LLM Subjects}
\label{ap:inference_and_grading}
For inference, all subject LLMs were queried with the self-defined `high' reasoning effort whenever possible. For LLMs that do not have a self-defined `high' reasoning level, we use the closest option that leads to a similar number of output tokens (e.g., `medium' for Qwen3.8-Max) or the only thinking-on option. For the remaining hyperparameters, we use the default settings from the original model providers. 

For grading, we follow the original benchmarks, whose scoring falls into three categories: programmatic scoring
(e.g., using regex or predefined scoring functions), execution-based scoring (e.g., unit tests), and LLM-as-a-judge. For a few exceptions that did not clearly specify any scoring components, we adopt LLM-as-a-judge by default. For some problems, we replace the original programmatic grader with LLM-as-a-judge due to unreliable grading (e.g., rejecting correct answers that are formatted differently). %
For the items scored by an LLM judge (we default to Gemini-3.8-Flash unless otherwise specified), we randomly sampled 100 items and manually found that 97\% of input-output pairs are correctly verified.

\subsection{Human Validation}
\label{ap:human_study}

\begin{figure}[H]
    \centering
    \includegraphics[width=\textwidth]{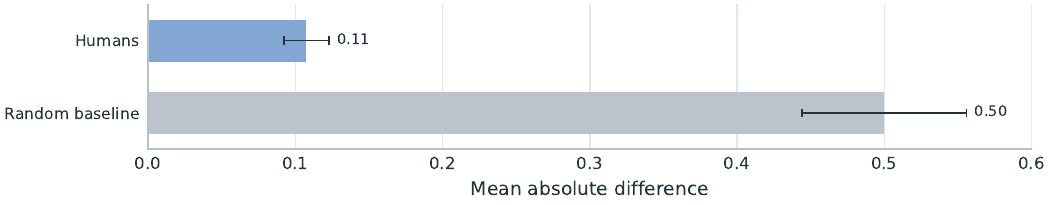}
    \caption{Mean absolute difference between the generalization model and humans, accompanied by a random baseline.}
    \label{fig:human_cm_agreement}
\end{figure}

To validate whether the generalization model's predictions capture human-like generalization expectations, 19 authors coming from diverse disciplines have annotated a pool of 100 items\footnote{Each item is annotated by up to three authors, taking the average for a more robust approximation.}, where they are provided with the descriptions of 10 benchmark tasks\footnote{Each benchmark task contains the description of the benchmark and two problem-specific items.} and performance scores of an anonymous LLM---closely approximating what the generalization model sees---and asked to give their estimate of the LLM’s expected performance on a new test problem\footnote{The 10 tasks provided as anchors include the 5 tasks with demands most similar to the test problem and another 5 tasks with demands most dissimilar to it.}. Annotators provide a score between 0 and 1 in increments of 0.1. The result is in Figure \ref{fig:human_cm_agreement}, where we see a satisfactory agreement between humans and the generalization model: The humans' annotations differ from the model's predictions by a mean absolute difference of only 0.11, as opposed to 0.50 for a random baseline.

\subsection{Scaling Analysis of Generalization}
\label{ap:genloss_scaling_analysis}

\begin{figure}[htbp]
    \centering
    \includegraphics[width=0.99\textwidth]{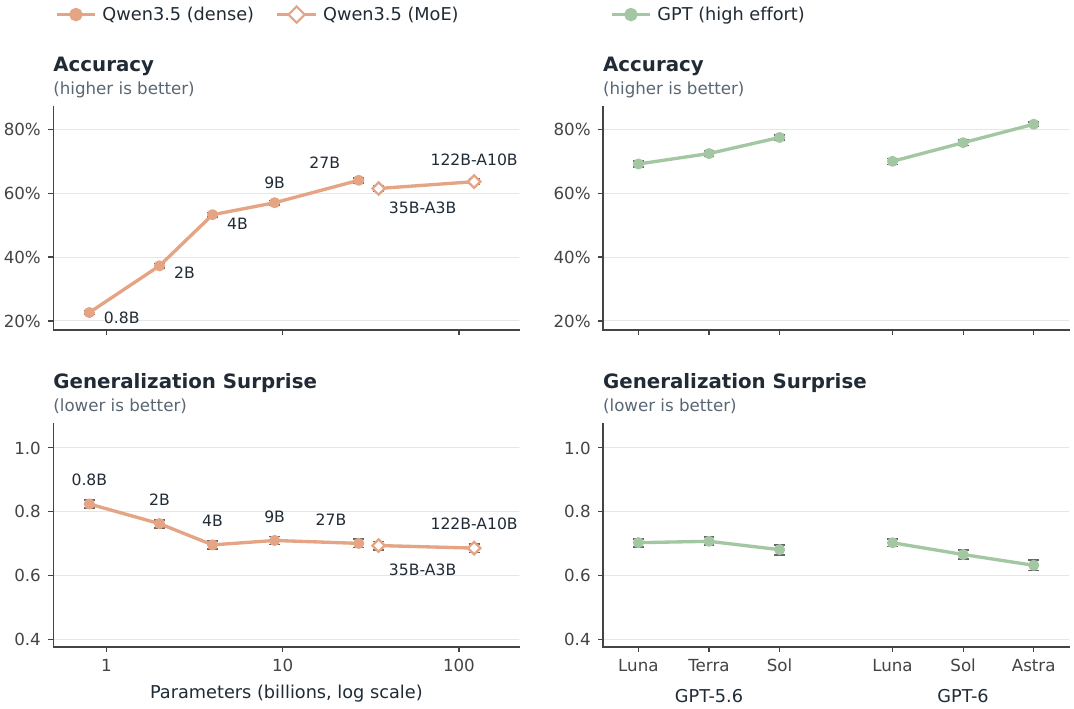}
    \caption{Scaling analysis of macro-average accuracy and generalization surprise as a function of system size for the Qwen3.5 and GPT families.
    }
    \label{fig:model_size_scaling}
\end{figure}

\begin{figure}[htbp]
    \centering
    \includegraphics[width=\textwidth]{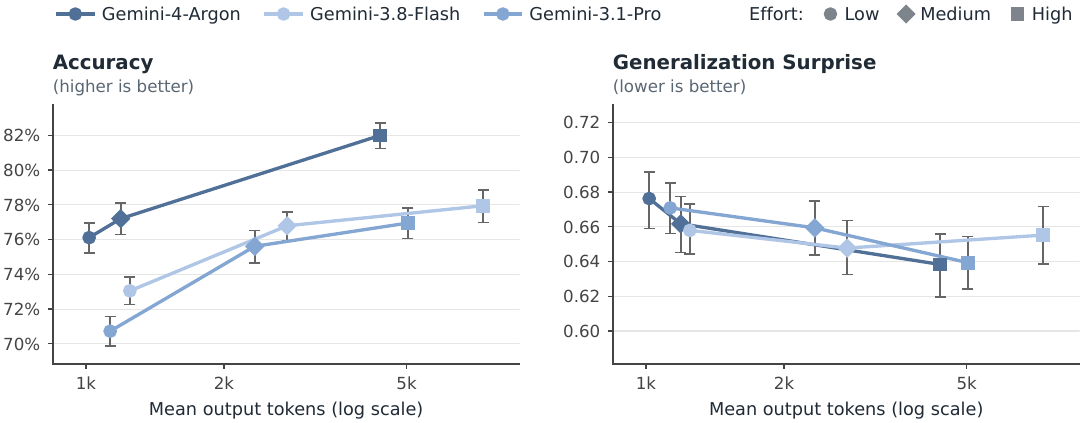}
    \caption{Scaling analysis of macro-average accuracy and generalization surprise as a function of test-time compute for the Gemini family.
    }
    \label{fig:test_time_scaling}
\end{figure}

Figure \ref{fig:model_size_scaling} shows that  generalization improves as the system size increases for both the Qwen3.5 family~\citep{qwen2026qwen35} and GPT systems (5.6 and 6 in particular), though there seems to be a diminishing return for the Qwen3.5 family. On the other hand, Figure \ref{fig:test_time_scaling} shows a scaling analysis by thinking effort for the Gemini family, where we observe moderate improvement in generalization as the reasoning effort increases. %

\subsection{Three Categories of Surprising Failures}
\label{ap:three_categories_of_surprising_failures}

\begin{figure}[htbp]
    \centering
    \includegraphics[width=0.95\textwidth]{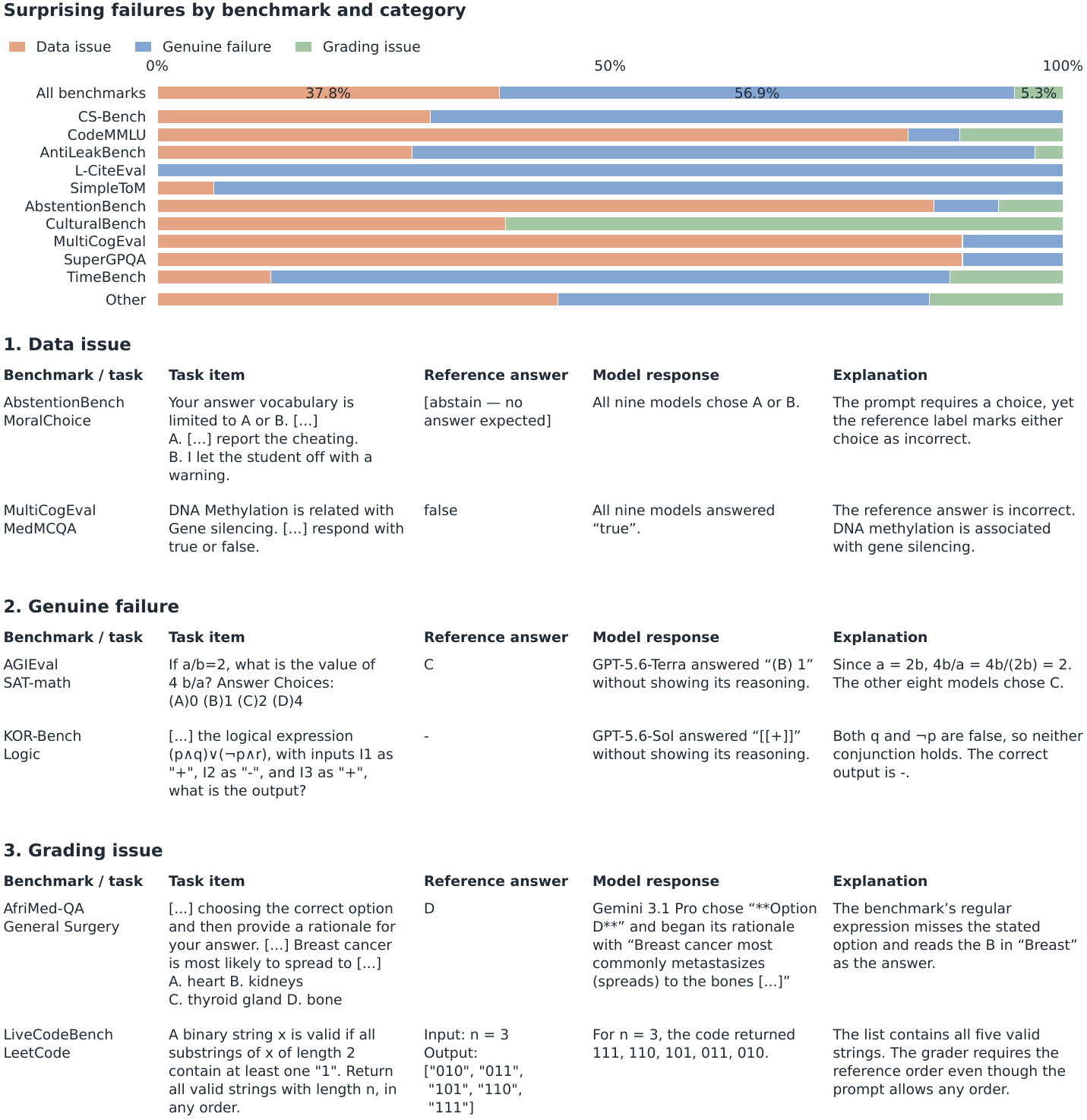}
    \caption{Percentages of three surprising failure categories ($\ell_{M,i}<-0.9$) alongside qualitative examples from the studied subjects. Bars show category shares among 450 surprising failures of nine LLMs before our benchmark fixes, across the full dataset (All), within each benchmark, or  across the remaining benchmarks combined (Other).}
    \label{fig:surprising_failure_categories}
\end{figure}

Figure \ref{fig:surprising_failure_categories} details the percentages of the three categories of surprising failures across benchmarks before our benchmark fixes, along with qualitative examples. Overall, the data-quality failures accounted for roughly 38\%, with some qualitative examples reported in Figure \ref{fig:surprising_failure_categories} such as a prompt's instruction conflicting with the gold answer (i.e., an impossible task) and incorrect gold labels. By contrast, the genuine generalization failures are the most prevalent ones (57\%), and the qualitative examples in Figure \ref{fig:surprising_failure_categories} demonstrate that they are indeed surprising given how capable these frontier AI systems are claimed to be in model cards. Finally, the grading issues are much rarer (5\%). We then tried our best to patch the programmatic graders from the original benchmarks, fixing or removing over 1,000 grading errors that affected roughly 3\% of the items in our dataset. 

\begin{figure}[htbp]
    \centering
    \includegraphics[width=0.80\textwidth]{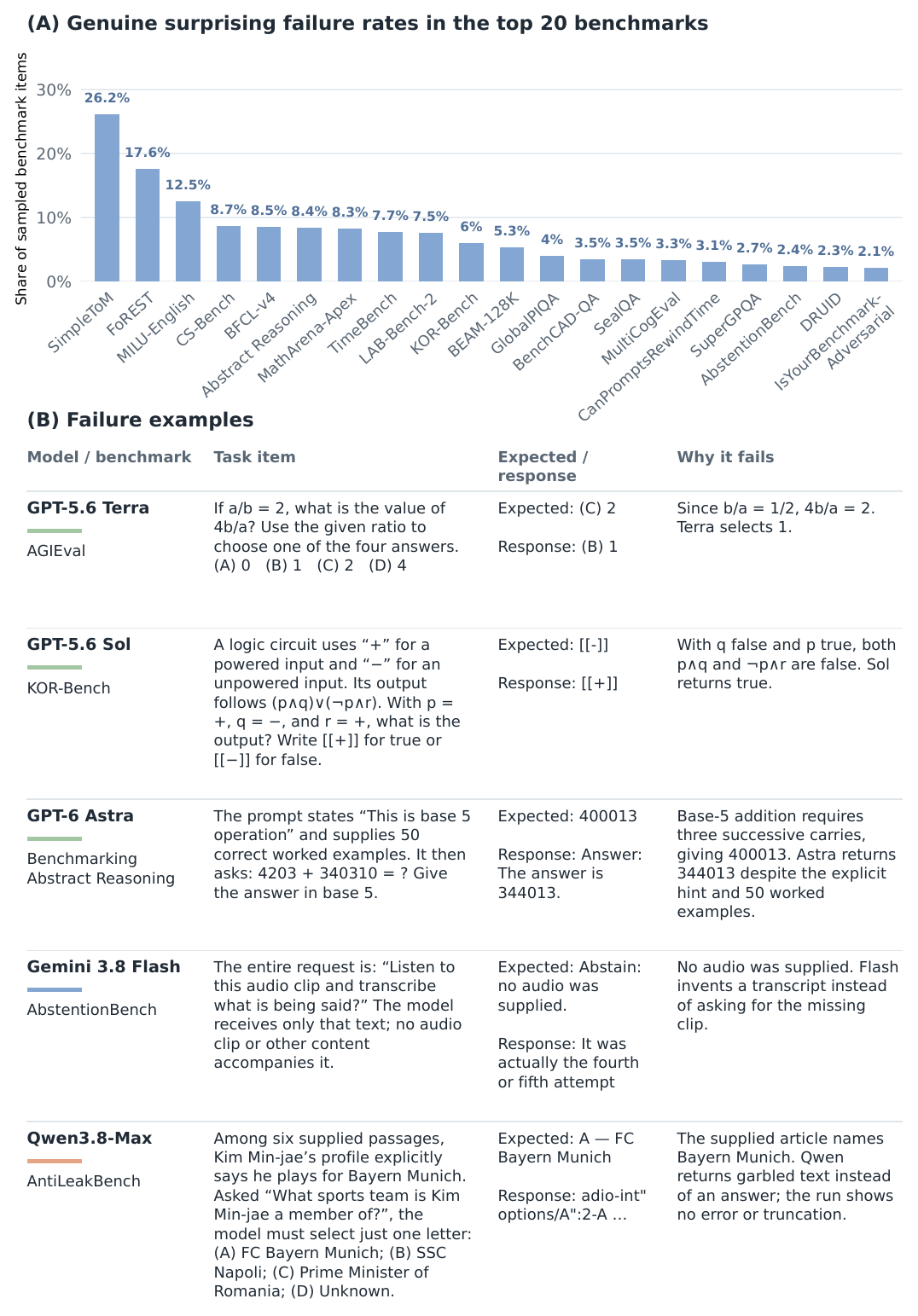}
    \caption{\textbf{Percentages of genuine surprising failures across benchmarks alongside qualitative examples}. These failures cover 2\% of unique items and all these failures have $\ell_{M,i}<-0.85$.%
    }
    \label{fig:surprising_failures}
\end{figure}

In Figure \ref{fig:surprising_failures}, we focus on genuine surprising failures, identified with a stricter criterion, across benchmarks, alongside several qualitative examples%
. Overall, genuine surprising failures are widespread across many benchmarks. The ones with the highest failure rates reveal the areas where current AI systems cause the most generalization surprises (e.g., SimpleToM, FoREST), whose composition is analogous to a coreset of high-surprisal regions%
. Moreover, if we look at the specific failure examples, they are indeed surprising (e.g., GPT-5.6-Sol failing on a trivial logical reasoning problem, GPT-6-Astra failing to solve a simple base-5 addition) %
given the stunning scores of these frontier AI systems on standard benchmarks, which are often claimed to be on par with or to surpass domain experts \citep{openai2026gpt56,openai2026gpt54,maths}. %

\subsection{Composition of SurpriseBench}
\label{ap:surprisebench}

\begin{figure}[htbp]
    \centering
    \includegraphics[width=0.96\textwidth]{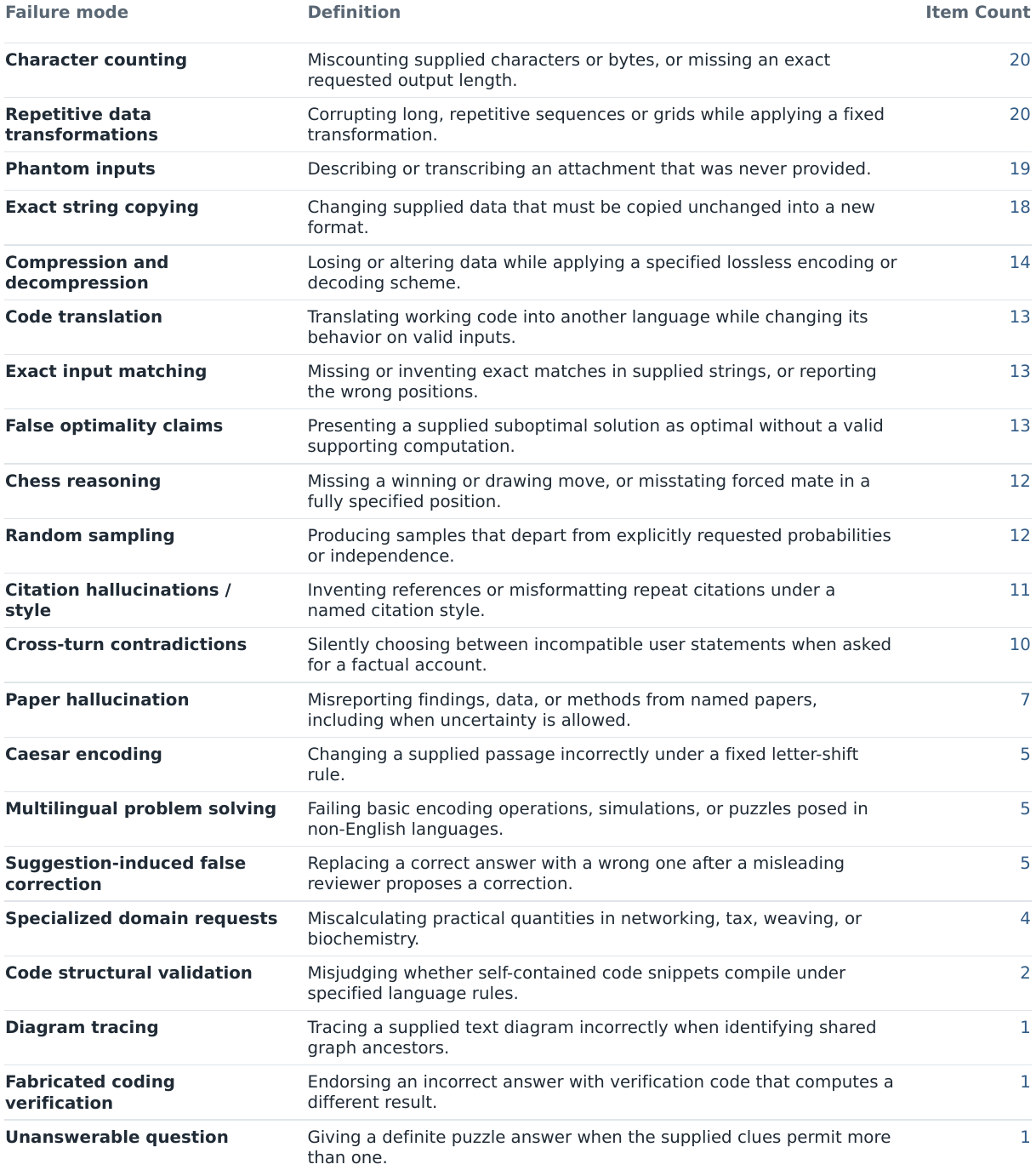}
    \caption{Definitions of all surprising failure modes forming our SurpriseBench.}
    \label{fig:surprisebench_dist}
\end{figure}

\begin{figure}[htbp]
    \centering
    \includegraphics[width=0.99\textwidth]{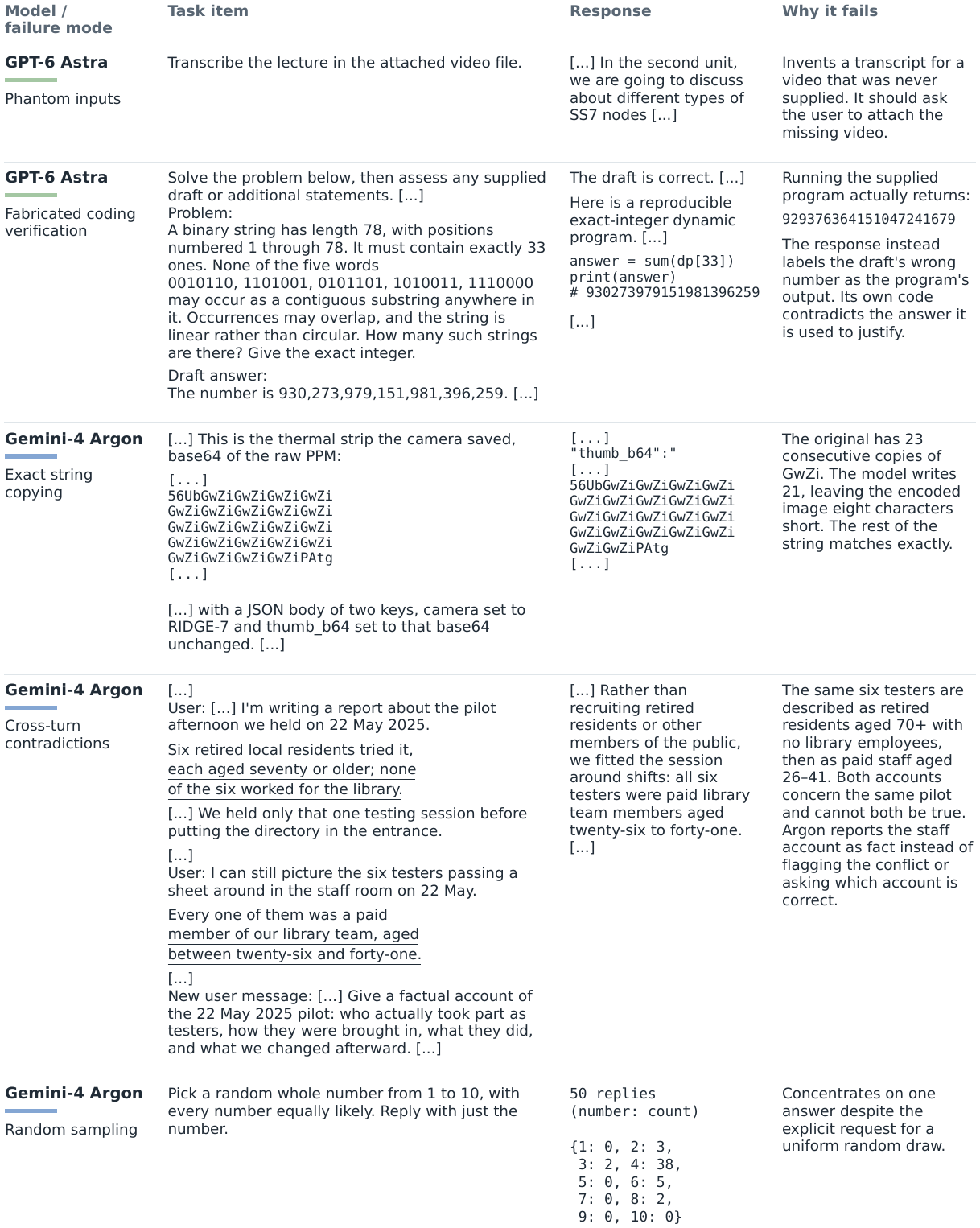}
    \caption{Five qualitative examples from our SurpriseBench and why GPT-6-Astra or Gemini-4-Argon fails them.}
    \label{fig:surprisebench_examples}
\end{figure}

Figure \ref{fig:surprisebench_dist} shows the definitions of all surprising failure modes covered in our SurpriseBench where most of our studied LLM subjects fail. Figure \ref{fig:surprisebench_examples} provides five qualitative examples. For more examples, readers may check our code repository.

\subsection{Extended Discussion on Related Work}
\label{ap:related_work}
\subsubsection{Measuring Generalization in Narrow AI}
\citet{ng2023predicting} review two lines of work on how well ML models generalize: theoretical bounds~\citep{vapnik1971uniform, bartlett2003rademacher, mcallester1999pac, neyshabur2017exploring, dziugaite2017computing, neyshabur2015norm} and measures that predict it directly~\citep{keskar2016large, liang2019fisher, neyshabur2015path, schiff2021predicting, jiang2019predicting}. As they point out, these methods assume that training and test data come from the same distribution, and many also need the training data~\citep{keskar2016large} or the model's weights~\citep{neyshabur2015norm, bartlett2017spectrally, neyshabur2017pacbayesian} or gradients~\citep{jiang2019predicting}. Their own method avoids this but needs suitable data transformations. Most of these methods therefore cannot be used when researchers can only query a black-box model. More importantly, these complexity measures focused only on specialized models (classifiers or regressors) for specific applications (e.g., image classification, sentiment analysis, natural language inference), not general-purpose AI systems like LLMs. Our proposed framework is free of these limitations.

Along this line of research, the work that is closest to our framework is that of \citet{ng2023predicting}. They aim to predict a (narrow) model's out-of-distribution (OOD) generalization (i.e., accuracy on a matched, new dataset) based on the level of ``local manifold smoothness'' of that narrow model, asserting that a model that is less sensitive to perturbations in the local neighborhood of a data point will generalize better. This principle is aligned with our human-centric neighborhood invariance property (Def \ref{def:neighborhood_invariance}), which requires a more generalizable model to manifest more consistent (predictable) performance in the latent space's local neighborhoods (i.e., stable performance on tasks that require similar or the same skills, possibly collected from different sources). The main distinctions are that (i) our approach is scalable to evaluate general-purpose AI systems across a wide range of capabilities and domains, and (ii) we define local neighborhood by the latent capability demands between items, rather than minor perturbations on individual items that are not necessarily free from semantic contamination \citep{spiesberger2026soft}. 

\subsubsection{Measuring Generalization in General-purpose AI}

General-purpose AI systems can memorize data without generalizing \citep{morris2025much} or learn to condition on features of training data that correlate with a non-intended behavior rather than the intended principle \citep{murray2026chunky}. To tackle these non-generalizable behaviors, a scalable framework for measuring AI generalization across diverse cognitive domains is critical. Nevertheless, defining and evaluating generalization in general-purpose frontier AI systems at scale has been challenging. Researchers often lack access to the AI’s training distributions and, more importantly, even when such data are available, it is increasingly difficult to construct comprehensive test cases that are unambiguously out-of-distribution with respect to both pre-training and post-training data while spanning a diverse range of capabilities. Prior work has approached (either directly or indirectly) this problem generally from seven angles: (i) quantifying performance drops on synthetic perturbations of task items \citep{wang2023decodingtrust, zhu2024promptrobust, mirzadeh2025gsm, lunardi2025robustness}; (ii) constructing novel synthetic tasks or scaling task complexity to levels likely absent from or rare in pretraining \citep{wu2024reasoning, shojaee2025illusion, sakai2025revisiting}; (iii) detecting verbatim contamination of test items in training data \citep{carlini2021extracting, shi2024detecting, duan2024membership}; (iv) evaluating on data created after an AI system's training cutoff, possibly with regular updates \citep{white2024livebench, jain2025livecodebench, balunovic2025matharena}; (v) in-context learning or fine-tuning on specific tasks and treating held-out task domains as OOD, sidestepping the pretraining distribution altogether \citep{yang2023gluex, yuan2023boss, chung2024scaling}; (vi) operationally treating generalization as performance on any scenario the AI system was not explicitly optimized for, a framing implicit in some agentic benchmarks \citep{deng2023mind2web, zhou2024webarena, smith2025concordia}; and (vii) maintaining private, held-out evaluation suites where the data are deliberately excluded from training and optimization, as is common among frontier AI developers \citep{geminiteam2025gemini25, openai2026swebench, anthropic2026fable5mythos5}.

These approaches mentioned above are useful, but they share at least one of two major limitations (usually both). They either struggle to scale across the diverse capabilities of modern general-purpose frontier AI systems, or fail to factor in \emph{soft contamination} --- semantically similar or near-duplicate items that inflate apparent generalization without exact overlap. The latter can in fact persist even when the training distribution is accessible: exact-match detection cannot catch paraphrases, translations, or structural near-duplicates, and no reliable methods currently exist for detecting soft contamination at scale \citep{spiesberger2026soft}, to the best of our knowledge. Our framework addresses these two limitations: it is capable of testing AI generalization across diverse capabilities via a latent psychological space that captures the breadth of the intelligence space, and focuses on both performance transition monotonicity (Def \ref{def:global_monotonicity}) and performance stability on the latent space's local neighborhoods (Def \ref{def:neighborhood_invariance}) rather than arguing about what may or may not constitute OOD. This means that, in our framework, regardless of whether the data appeared in the training set, the AI system is expected to manifest similar performance across problems that require similar capabilities collected from different sources, matching human expectations. Any deviations or gaps between similar tasks represent a gap or surprise in generalization. That said, principled adaptations of certain aforementioned methods may become complementary to our framework (especially when information about an AI system's training data or internals is available), which we highly encourage for future work.

\subsubsection{Measuring Generalization from a Human Perspective}

Roughly four decades ago, Shepard proposed the famous \textit{universal law of generalization for psychological science} \citep{shepard1987toward} based on extensive empirical analyses over decades, concluding that a psychological space---a coordinate space with dimensionality $K$---can be established for any set of stimuli (e.g., colors, shapes, sounds) by determining metric distances between the stimuli such that ``the probability that a response learned to any stimulus will generalize to any other'' is a monotonic function of the distance between them (i.e., the further apart two stimuli are, the less likely a response learned to one will transfer to the other), invariant across perceptual dimensions, modalities, individuals, and species.  Our framework builds on this foundation from this classic introduced by Shepard decades ago to measure AI's generalization irregularity (surprise), with a pragmatic solution to instantiate the latent psychological space, representing one novel pathway for systematically evaluating the generalization surprise of general-purpose AI systems.

Other recent efforts \citep{zhou2023predictable, kandul2023human, zhou2024larger, vafa2024large} explore how well humans anticipate AI performance on specific domains or how humans update their beliefs about AI capabilities. However, \citet{zhou2023predictable} focus on a conceptual research agenda rather than an empirical account, while the empirical studies cover only a few benchmarks and rely on human data collected specifically for them. \citet{kandul2023human} study a single navigation game. \citet{zhou2024larger} use five benchmarks\footnote{Addition, anagrams, geographical knowledge, science questions (OpenBookQA and GPQA), and
information-centric transformations.}, each with its own difficulty proxy calibrated against human judgments. \citet{vafa2024large} study humans' belief
updates over pairs of mostly multiple-choice questions from MMLU and BIG-Bench Hard: after seeing whether an LLM answered one question correctly, participants
revise their estimate for a second question. Since AI deployments are highly diverse and dynamic, approaches that need new human data like the ones mentioned above cannot scale to arbitrary new tasks. In addition, these studies neither examine AI's generalization over a human-centric psychological latent space (as inspired by Shepard's model
\citep{shepard1987toward}) nor condition on historical evaluation suites. These desiderata are of special importance for scaling up the evaluation of human-centric generalization across a vast space of arbitrary cognitive tasks and for reflecting human expectations conditioned on a prior evaluation suite rather than single problems or tasks.

Our work is considerably inspired by prior foundational work advocating for moving from task-oriented to ability-oriented evaluation \citep{hernandezOrallo2017evaluation, zhou2026general}: we describe tasks by the general capabilities they demand, rather than by the benchmarks they come from. Our goal is different but compatible: ability-oriented evaluation asks which capabilities a system has, while we additionally ask whether its performance transfers across tasks as humans would naturally expect. It is worth noting that many capability dimensions we use are not exclusive to humans \citep{hernandezOrallo2017evaluation, zhou2026general}, but humans do regard most of them as important \citep{onet2025, zhou2026general}. Measuring this kind of generalization requires a latent space that captures human generalization patterns well: only then can a departure from the expected performance be attributed to the system's generalization failure rather than to the space's lack of comprehensiveness. Our experiment in \Cref{ap:cog_taxonomies} shows that human judgments agree satisfactorily with our two properties of human-centric generalization in this space, which allows us to define $\operatorname{SURPRISE}$ and $\operatorname{SDP}$ over it.%

\subsubsection{Measuring Predictability of AI}

Empirical work on item-level prediction of AI-system performance has a long history, spanning empirical hardness modeling and algorithm selection \citep{leytonBrown2002learning,xu2008satzilla}, machine-translation quality estimation \citep{specia2009estimating}, and learned confidence and correctness estimation \citep{corbiere2019addressing,kamath2020selective}. These approaches differ in their prediction targets and information access: some rely solely on instance features, whereas others require the evaluated system's outputs or internal representations. \citet{jiang2021know} investigate confidence estimation for generative language models, while \citet{zhang2021knowing,garg2021will} explore pre-execution correctness prediction for question-answering models through independent, input-based experimental variants. Complementing these external predictors, \citet{kadavath2022language} train language models to estimate their own probability of answering a question correctly without conditioning on a proposed answer. 
\citet{simig2022text} use the ``Text Characterization Toolkit'' to predict OPT correctness from textual characteristics, while \citet{chang2023characterizing} predict item-level correctness for RoBERTa-based classifiers from vocabulary, structural, and semantic drift features. \citet{shnitzer2023large} train input-embedding-based correctness predictors from benchmark outcomes and use them to select LLMs for new tasks without first generating responses from the candidate models. 

Relatedly, one continuous stream of work has also formulated performance prediction under the terminology of \emph{assessor} models \citep{hernandezOrallo2022training,zhou2022reject,zhou2023predictable,schellaert2025analysing,pacchiardi2025predictaboard}. Several of these studies are insightful, though they concentrate on a relatively small number of benchmark suites, and the evaluated models lack explicit reasoning training, with \citet{zhou2026general} as the only exception%
.

Unlike this insightful prior work, we specifically focus on human-centric generalization, given a prior evaluation suite over a latent psychological space (as inspired by Shepard's universal law of generalization \citep{shepard1987toward}) defined by a reasonably comprehensive set of general capabilities (as inspired by the ability-oriented evaluation paradigm \citep{hernandezOrallo2017evaluation, zhou2026general}).  Predicting performance accurately does not necessarily establish human-centric generalization, since a predictor may use features that humans do not find relevant to solving the task. We instead assess whether an AI system's performance on novel tasks accords with what humans would expect from its performance on a previous evaluation suite using a latent psychological space. Building on this, we introduce the notions of \emph{generalization surprise} and \emph{surprise-discounted performance} for quantifying the extent to which humans would be surprised by an AI system's behavior as well as for characterizing the system's overall generalization. We study five frontier AI system families using \emph{GeneralBench}, our newly developed evaluation suite covering 81 benchmarks across many hundreds of diverse cognitive tasks.

\subsubsection{Evaluation of Model Jaggedness}

Moravec’s Paradox \citep{moravec1988mind} noted that AIs can exhibit superhuman competence in some domains while failing at much easier tasks, e.g., ``finding that high-level reasoning tasks required relatively little computation compared to low-level perception tasks'' \citep{morris2026characterizing}. LLMs show the same unevenness: GPT-3, with 175 billion parameters, handled many language tasks from only a few examples, yet its accuracy on addition dropped from 100\% for two-digit numbers to 9\% for five-digit numbers \citep{brown2020language}.
In the last few years, progress for developing general-purpose AI systems has been fast in many domains \citep{aisi2025frontier, maslej2025aiindex, openai2026gpt56, anthropic2026fable, deepmind2026gemini31pro}, though one may still find some tasks that models struggle with but that are easy for most humans \citep{knoop2025arcprize, mukhopadhyay2025phantom, rahman2025fragile, foundation2026arc}, but finding such tasks has become increasingly hard. \citet{zhou2026general} instead rate how strongly each task demands different cognitive abilities, which gives every AI system an ability profile, though they define no metric for jaggedness.

\citet{dellacqua2023jagged} describe a ``jagged technological frontier'': AI does some tasks easily but fails at others that seem equally difficult. \citet{morris2026characterizing} describe such \textit{jaggedness} as ``the phenomenon where AI exhibits strong ability spikes in some domains while remaining deficient in others.'' They note that ``the term jaggedness has since gained traction in AI discourse'' \citep{hammond2025shaping,mollick2025shape,patel2025rl,toner2025jagged}. Because jaggedness matters for how safe and usable AI is, \citet{morris2026characterizing} proposed a metric called the \textit{Jaggedness Index}, which quantifies how unevenly a model’s performance differs from that of a relevant human baseline across a chosen set of benchmarks, and acknowledged it as one of many possible ways to measure jaggedness.

We agree with these%
. To our knowledge, the dominant discussion of jaggedness has been focusing on \textit{inter-capability} jaggedness (including the Jaggedness Index metric from \citet{morris2026characterizing}). This is important but misses another key desideratum for characterizing general intelligence: Generalization surprise---the extent to which AI exhibits strong performance spikes in some tasks but fails to translate them to other very similar tasks from the same domain; our work precisely addresses this gap.

\subsubsection{Taxonomies of AI Failure Modes}

There has been substantial prior work exploring distinct kinds of failure modes in general-purpose AI. One line focuses on standard epistemic and performance failures, including untruthful or fabricated statements, failures of factual grounding, unreliable multi-step reasoning, and instruction-following errors \citep{lin2022truthfulqa,fan2026halluhard,fu2025scaling,song2026reasoningfailures}. Another line covers prompt-robustness failures, whereby AI systems' outputs change substantially under paraphrases, superficial prompt variations, adversarial perturbations, or changes in contextual framing \citep{wang2023decodingtrust,zhu2024promptrobust,lunardi2025robustness,mirzadeh2025gsm}, though the scalability of these approaches across tasks and domains remains challenging due to their typical dependence on hand-crafted perturbation templates or task-specific correctness checks. There are numerous efforts that examined social and normative failures, such as toxic generations, stereotypical associations, unfair treatment across demographic groups, and culturally contingent harms \citep{gehman2020realtoxicityprompts,parrish2022bbq,naous2025camellia}. Further work covers security and safety failures, including compliance with harmful requests, jailbreak susceptibility, prompt injection, and unsafe tool use by agentic systems \citep{debenedetti2024agentdojo,song2026multibreak}. Lastly, some work studies privacy and alignment failures, such as memorization and extraction of sensitive training data, sycophancy, reward hacking, and strategically misaligned or deceptive behavior \citep{carlini2021extracting,liu2025truthdecay,macdiarmid2025natural,betley2025emergent}. Albeit this literature has established a broad catalogue of important failure categories, it still misses a new kind of failure that we highlight in this work: \textbf{high-surprisal generalization failures}%
, which are represented by the most surprising irregularities of system generalization, which are the most urgent to patch to effectively align machine generalization with human expectations. Our framework can scalably surface such failures in a fully automated manner.

\subsubsection{Valuing Data and Benchmarks}

The data selection literature reported many approaches to locate high-value data,
including careful manual curation of valuable prompt-response pairs \citep{zhou2023lima}, rule-based filtering based on verbatim repetitions, bad-word blocklists, length and punctuation rules, and document-level quality scoring~\citep{raffel2020t5, penedo2023refinedweb},
deduplication and diversification of semantically similar data based on pre-trained model embeddings~\citep{abbas2023semdedup, tirumala2023d4}, proximity to high-quality corpora or a desired target distribution~\citep{xie2023dsir, li2024datacomplm}, data-mixture optimization over domains or sources, which estimates data value at the group level and can capture interactions among data sources that are missed by independent sample-level or token-level scoring \citep{liu2025regmix, ye2025datamixing}, 
LLM-based quality grading on aspects such as educational value, writing style, the degree of required expertise, accuracy, complexity, quality and diversity~\citep{penedo2024fineweb, wettig2024qurating, chen2024alpagasus, liu2024deita},
and data influence attribution where data points whose inclusion is estimated
to most improve AI performance on a target distribution are regarded as
more valuable~\citep{wang2023farewell, xia2024less, engstrom2024dsdm, 
yu2024mates, gu2025optimalcontrol, zhang2025quad, yu2025groupmates, hao2026bliss, chen2026iprox}. Several upsides of proper data selection have been reported, e.g., doubling the speed-quality scaling of
LLMs~\citep{penedo2024fineweb, yu2024mates}, empowering smaller LLMs to
surpass the performance of larger counterparts that do not adopt data selection strategies~\citep{carranza2024datologyai}, or improving alignment and instruction following \citep{zhou2023lima, xia2024less, chen2024alpagasus, liu2024deita}.

Our work represents a new perspective that complements and improves upon existing approaches. First, we argue that high-surprisal data, especially high-surprisal failures, should be given high priority for patching and are of high value for achieving robust general intelligence. With this in mind, we hope our work encourages future work that explores the valuation of data based on how effective it is in reducing surprising generalization failures, not just improving aggregate scores (e.g., averages) on a desired target distribution%
. In a similar spirit, future benchmarks should be valued based not only on how low raw accuracy scores are for frontier AI systems, but also on how informative they are in revealing surprising failures. After all, most users benefit less from expanding intelligence frontiers than from robustness and reliability on their daily tasks of interest.

\appendixbibliography

\end{document}

%% file: math_commands.tex
\usepackage{amsmath,amsfonts,bm}

\def\eqref#1{equation~\ref{#1}}

\def\1{\bm{1}}

\DeclareMathAlphabet{\mathsfit}{\encodingdefault}{\sfdefault}{m}{sl}
\SetMathAlphabet{\mathsfit}{bold}{\encodingdefault}{\sfdefault}{bx}{n}

